\documentclass{article}
\usepackage{microtype}
\usepackage{graphicx}
\usepackage{booktabs}
\usepackage{listings}
\usepackage{amsmath,amssymb,amsthm}
\usepackage[hyphens]{url}
\usepackage[hidelinks,hyperfootnotes=false]{hyperref}
\ifdefined\pdfpagewidth\else
  \ifdefined\pagewidth
    \let\pdfpagewidth\pagewidth
  \else
    \let\pdfpagewidth\paperwidth
  \fi
\fi
\ifdefined\pdfpageheight\else
  \ifdefined\pageheight
    \let\pdfpageheight\pageheight
  \else
    \let\pdfpageheight\paperheight
  \fi
\fi
\usepackage[preprint]{icml2026}
\hypersetup{pdfsubject={Preprint}}
\makeatletter
\renewcommand{\ICML@preprint}{}
\makeatother

\DeclareMathOperator*{\argmax}{argmax}
\newcommand{\E}{\mathbb{E}}
\newcommand{\Prb}{\mathbb{P}}
\newcommand{\ind}{\mathbf{1}}
\newtheorem{proposition}{Proposition}
\icmltitlerunning{Where Should the Next Sample Go? A Marginal-Gain Policy for Budgeted Self-Consistency}

\begin{document}
\twocolumn[
\icmltitle{Where Should the Next Sample Go? \texorpdfstring{\\}{ }
 A Marginal-Gain Policy for Budgeted Self-Consistency}

\icmlsetsymbol{equal}{*}
\begin{icmlauthorlist}
  \icmlauthor{Siyang Wang}{equal,pku}
  \icmlauthor{Ziwei Wang}{equal,pku}
  \icmlauthor{Dongjin Wang}{pku}
  \icmlauthor{Honggang Liu}{pku}
  \icmlauthor{Ruixun Zhang}{pku}
\end{icmlauthorlist}
\icmlcorrespondingauthor{Ruixun Zhang}{zhangruixun@pku.edu.cn}

\icmlaffiliation{pku}{School of Mathematical Sciences, Peking University, Beijing, China}

\icmlkeywords{Test-time compute, self-consistency, allocation}
\vskip 0.3in
]

\printAffiliationsAndNotice{\icmlEqualContribution}

\begin{abstract}
Self-consistency improves language-model reasoning by voting over sampled
answers, but uniform sampling spends the same number of samples on every
question. We study budgeted self-consistency: a batch of questions shares
one token budget, and after every response a controller decides which
question receives the next sample. The one-step value of a sample is the
signed change in vote correctness, since a new answer can correct the
leader or overturn a correct one, and it factors into the probability
that the leader changes and the conditional benefit of that change. We
predict this gain with a ridge model on three prefix features (sample
count, vote margin, and whether the latest answer agrees with the
leader), divide it by a running token-cost forecast, and sample greedily.
Adding seven further vote and length features does not lower cost: the
ten-feature predictor needs more tokens at 20 of 24 transfer targets, and
we show that a predictor with lower squared error can be a strictly worse
allocator. Across twelve source-to-target transfers over seven answer
pools from Qwen2.5-1.5B and Qwen2.5-7B, the policy reaches matched
accuracy with 29.8\% fewer tokens than uniform sampling and, on average,
12.7\% to 24.9\% fewer than five adaptive baselines (Blend-ASC and
PETS-Online, respectively). At matched accuracy, the ten-feature predictor requires more tokens than the three-feature predictor at 20 of 24 transfer targets.
\end{abstract}

\section{Introduction}
\label{sec:introduction}
In large-scale offline workloads such as synthetic data generation,
distillation, and annotation, token efficiency affects both cost and
coverage. Reducing the tokens needed for a reliable output allows more
prompts to be processed under a fixed budget. Self-consistency is a
widely used approach to improving language model reasoning by aggregating
multiple sampled answers \citep{sc}. Uniform sampling, however, assigns
the same number of answers to every question, even when some votes
settle early and others remain unresolved. The challenge is to decide
which question should receive the next sample as answers arrive.

\begin{figure}[t]
    \centering
    \includegraphics[width=\linewidth]{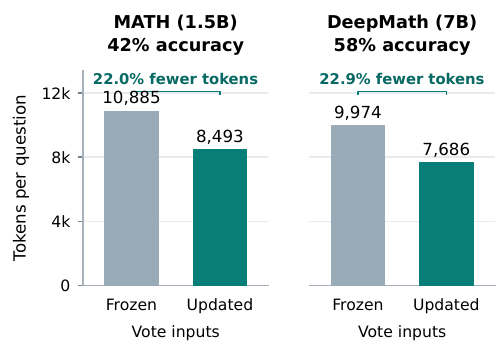}
    \caption{
    \textbf{Updating vote information reduces token cost.}
    Tokens per question required to reach 42\% accuracy on MATH
    and 58\% on DeepMath.
    Both policies update sample count and token-cost estimates.
    The frozen-input control fixes vote margin and latest-answer
    agreement after the four-answer probe and uses a refitted
    gain predictor.
    }
    \label{fig:intro-vote-updates}
\end{figure}

A fixed sample count ignores what the answers have already revealed.
With four identical votes, a fifth answer cannot change the winner;
with a 2--2 split, it can. Questions with equally close votes can also
differ in the token cost of another answer. As new answers arrive,
their sampling priorities can change. In a controlled ablation,
updating vote information reduces the tokens needed to reach the same
accuracy by 22.0\% on MATH and 22.9\% on DeepMath relative to freezing
that information after the initial probe, even when both policies
continue to update sample count and token-cost estimates
(Figure~\ref{fig:intro-vote-updates}).

Updating the vote tells us when a question’s priority may change. The next question is what that priority should measure. A close vote can be easy to overturn even when both leading answers are wrong. We therefore learn how much one more answer is expected to improve vote correctness, counting both corrections and harmful reversals. After each response, a lightweight model
predicts this gain from sample count, vote margin, and whether the
latest answer supports the leader. Observed answer lengths supply
the cost forecast. The policy selects the eligible question with
the highest predicted gain per token and updates its priority after
the response. Reference answers provide training labels; deployment
uses only observed answers and token usage.

We evaluate on seven answer pools, including MATH~\citep{mathdata}
and DeepMath-103K~\citep{deepmath103k}, using Qwen2.5 models at
1.5B and 7B. We assess both within-pool performance and transfer
across twelve source--target directions. Our contributions are as
follows.
\begin{itemize}
\item \textbf{A signed, cost-aware priority refreshed after every answer.}
We cast budgeted self-consistency as sequential allocation and show
that expected signed gains sum to the expected increase in correct
final votes (Proposition~\ref{prop:telescoping}). One answer can change
the plurality leader only through an explicit challenger set
(Section~\ref{sec:vote-changes}), so priorities must be updated as votes arrive.
Updating vote inputs saves 22.0\% of tokens on MATH and 22.9\% on
DeepMath relative to freezing them after the probe.

\item \textbf{Token savings that transfer across tasks and model sizes.}
With the predictor fitted on one pool and applied unchanged to another,
the policy reaches matched accuracy with 29.8\% fewer tokens than
uniform sampling on average over 24 targets in twelve directions, and
with 23.9\%, 19.7\%, and 12.7\% fewer than PETS-Offline, UAB-refresh,
and Blend-ASC (Section~\ref{sec:transfer}). It is cheaper than every
external baseline at 20 of the 24 targets; PETS-Offline is cheaper on
BBH Logic and Blend-ASC on one route into MATH.

\item \textbf{Prediction error is the wrong criterion for an allocation
predictor.} In a stylized multiple-choice model, each of the three
features carries allocation-relevant information that the other two
lack (Proposition~\ref{prop:three-vote-features}). With fitted gains,
however, an added feature can lower squared error while worsening the
ranking that selects the next call
(Proposition~\ref{prop:prediction-allocation}). In replay a ten-feature
extension needs more tokens at 20 of 24 transfer targets and 12 of 14
within-pool targets (Section~\ref{sec:feature-ablation}).
\end{itemize}

\section{Related Work}
\label{sec:related}

\paragraph{Adaptive self-consistency.}
Self-consistency aggregates multiple stochastic solutions \citep{sc}.
Adaptive-Consistency and Early-Stopping Self-Consistency stop sampling a
question once its votes agree \citep{asc,esc}. Difficulty-Adaptive
Self-Consistency and input-adaptive allocation set per-question compute
from predicted difficulty \citep{dsc,learncompute}, and Certaindex uses
evolving answer certainty for early exit and scheduling
\citep{certaindex}. These rules decide how long to continue on one
question. We rank all questions in a batch for the next sample under
one token budget, since the benefit of extra compute depends on both
the problem and the budget \citep{computeoptimal}.

\paragraph{Allocation across questions.}
The closest methods also reallocate after each answer. PETS-Offline
updates a Dirichlet posterior and samples the question with the largest
optimistic gain in the probability of identifying the population mode
\citep{pets}, following the optimistic knowledge gradient for crowd
labeling \citep{chen2013okg}. PETS-Online instead fixes a quota from
the initial vote pattern. UAB allocates by probe entropy under a
diminishing-return coverage objective \citep{uab}, Blend-ASC by a
mixture of vote-based uncertainty ranks \citep{blendasc}, and bandit
and shadow-price formulations by estimated difficulty or marginal
utility \citep{bandit,shadowprice}. These priorities measure
uncertainty about which answer is the mode. Ours is trained on the
signed change in reference-graded correctness. A switch between two incorrect answers contributes zero to the training target.

\paragraph{Value of information and decision-focused prediction.}
Ranking by expected one-step improvement is the knowledge-gradient
principle \citep{frazier2008kg}. Its one-step value can be negligible
or zero when a single observation cannot change the decision
\citep{frazier2010paradoxes}; a plurality vote with a two-vote lead is
such a state (Section~\ref{sec:vote-changes}). Our finding that a lower-error
gain predictor can allocate worse
(Proposition~\ref{prop:prediction-allocation}) parallels
decision-focused learning, which judges a predictor by the decisions it
induces \citep{elmachtoub2022spo}.

\section{Problem and Method}
\label{sec:method}

\subsection{Dynamic allocation under a token budget}
\label{sec:model}

We allocate a shared token budget by deciding which question should
receive the next answer. Consider a batch of \(Q\) questions with a
budget \(B\) of prompt-plus-completion tokens. The controller first
observes four answers per question, charging their cost to the same
budget. This probe supplies an initial vote and an estimate of answer
length. Subsequent decisions request one additional answer at a time.

Let \(z_{q,t}\) be the observed answer prefix for question \(q\) at
step \(t\), and let \(b_t\) be the remaining budget. The state is
\(s_t=(b_t,z_{1,t},\ldots,z_{Q,t})\).
An action \(a_t=(q,1)\) reveals the next answer to question \(q\)
and incurs its actual token cost \(C_t\). The policy uses only
information revealed before making that decision.

\paragraph{Answer clustering.}
We group arriving answers by a task-specific canonical key extracted
from the final answer. When a math key has no match, a bounded
symbolic check may match the answer to a cluster representative.
An unmatched usable answer starts a new cluster. Each cluster keeps
its first answer as representative and preserves earlier assignments
(Appendix~\ref{app:answer-clustering}).

Let \(v(z_q)\) denote the leading answer cluster under the fixed voting
rule in Appendix~\ref{app:vote}, and let \(m(z_q)\) be its
representative answer. Given the reference answer \(y_q^\star\),
define correctness by
\[
r_q(z_q)=\mathbf{1}\{m(z_q)\sim y_q^\star\},
\]
where \(\sim\) denotes equivalence under the frozen judge.
If no usable answer is available, we use an empty vote with
correctness zero. Batch accuracy is
\(R(s)=Q^{-1}\sum_q r_q(z_q)\).

Let \(C_{\rm init}\) be the probe cost and \(\tau\) the number of
subsequent actions. For budgets that cover the probe, the ideal
hard-budget objective is
\begin{equation}
\begin{aligned}
\max_{\pi}\;&
\mathbb E_\pi\left[
    Q^{-1}\sum_q r_q(z_{q,\tau})
\right]\\
\text{s.t.}\;&
C_{\rm init}+\sum_{t<\tau}C_t\le B
\quad\text{almost surely}.
\end{aligned}
\label{eq:objective}
\end{equation}
Reference answers define the training targets and evaluation metric;
they are not available to the selector. Because the next answer's
cost is unknown before generation, the evaluated controller uses
forecast-based admission, as specified in
Section~\ref{sec:controller}.

\subsection{When can another answer change the vote?}
\label{sec:vote-changes}
We group equivalent answers as they arrive and break ties by first
appearance, so the observed prefix alone determines which answer
clusters could take the lead on the next vote.
An additional answer can change current correctness only if it changes
the leading cluster. This gives an exact restriction on where
one-step gains can arise.

Let \(z\) contain \(n\) answers in arrival order, and let
\(\mathcal J(z)\) be the set of usable answer clusters observed in
this prefix. For each \(j\in\mathcal J(z)\), let \(I_j(z)\) be the
set of positions \(i\in\{1,\ldots,n\}\) whose answers belong to
cluster \(j\). Its vote count is \(c_j=|I_j(z)|\), and its first
arrival position is \(t_j=\min I_j(z)\). The current leader
\(a=v(z)\) has the largest vote count, with ties resolved in favor
of the smallest first arrival position.

For a prefix with a usable leader, define the set of challengers
\begin{equation}
\begin{aligned}
\mathcal S(z)=\{\,j\in\mathcal J(z)\setminus\{a\}:\ &
(c_j=c_a,\ t_j>t_a)\\
&\text{or }(c_j=c_a-1,\ t_j<t_a)\,\}.
\end{aligned}
\label{eq:switch-set}
\end{equation}
In the first case, the challenger is tied in votes, so \(t_j>t_a\)
follows from \(a\) being the current leader. In the second case,
the challenger trails by one vote but would win a tie against \(a\).

For a prefix with a usable leader, one additional answer changes
the leader if and only if it joins a cluster in \(\mathcal S(z)\).
In particular, a lead of at least two votes cannot be overturned
by one additional answer. If the prefix has no usable answer,
the first usable answer establishes a leader.

The condition explains why the value of sampling depends on the
current prefix. Four agreeing votes cannot be overturned by one
answer, whereas a 2--2 split can be resolved immediately.
It also shows why vote counts alone need not determine the next
transition: when the lead is one vote, arrival order matters.

\subsection{From vote changes to accuracy gains}
\label{sec:signed-gain}

The value of a vote change depends on whether it corrects an error
or overturns a correct answer. Let \(\xi\) be the next answer and
\(z\oplus\xi\) the updated prefix. Under a question-local response
law, define the expected one-answer signed gain as
\begin{equation}
\Delta_q(1\mid z)
=
\mathbb E\!\left[
r_q(z\oplus\xi)-r_q(z)\mid q,z
\right].
\label{eq:truegain}
\end{equation}
The realized increment is \(+1\) for a correction, \(-1\) for a
harmful reversal, and \(0\) otherwise. Thus
\(\Delta_q(1\mid z)\) equals the correction probability minus the
reversal probability.

Let
\(F=\{v(z\oplus\xi)\ne v(z)\}\)
be the event that the leader changes, including a change from an
empty vote. Define
\begin{equation}
\begin{aligned}
\rho_q(z)
&=\Pr(F\mid q,z),\\
\eta_q(z)
&=\mathbb E\!\left[
r_q(z\oplus\xi)-r_q(z)\mid q,z,F
\right],
\end{aligned}
\label{eq:gain-components}
\end{equation}
with \(\eta_q(z)=0\) when \(\rho_q(z)=0\).
Here \(\rho_q(z)\) is the probability that the leader changes, and
\(\eta_q(z)\) is the mean signed gain conditional on that change.
If the leader stays the same, its representative and correctness
stay the same. Conditioning on \(F\) gives
\begin{equation}
\Delta_q(1\mid z)=\rho_q(z)\eta_q(z),
\qquad
|\Delta_q(1\mid z)|\le \rho_q(z).
\label{eq:gain-decomposition}
\end{equation}
The bound follows from \(|\eta_q(z)|\le 1\). With a usable leader
and \(\mathcal S(z)=\varnothing\), the leader cannot change in one
step, so \(\Delta_q(1\mid z)=0\). When a vote change is possible,
we use labeled trajectories to estimate whether its expected effect
on correctness is positive or negative.

For a nonanticipating policy \(\pi\) with a bounded stopping step
\(\tau\), let \(\Delta(s_t,a_t)\) be the expected signed gain
conditional on the current state and selected action. The expected
increase in batch accuracy over the probe is
\begin{equation}
 \E_\pi[R(s_\tau)-R(s_0)]
 =\frac{1}{Q}\E_\pi\!\left[\sum_{t<\tau}\Delta(s_t,a_t)\right].
 \label{eq:accumulated-gain}
\end{equation}
Appendix~\ref{app:accuracy-selection} proves the identity and bounds
the error from using predicted gains.

\subsection{When does a vote feature improve allocation?}
\label{sec:vote-feature-value}

\paragraph{Gain features.}
For a prefix with \(n=|z|\) answers, let \(c_{(1)},c_{(2)}\) be
the first two counts under the fixed vote order, using
\(c_{(2)}=0\) if there is no second cluster. Let \(g_n\) be the
latest answer's cluster. We use
\begin{equation}
\phi(z)=
\left[
\frac{n}{32},
\frac{c_{(1)}-c_{(2)}}{n},
\ind\{g_n=v(z)\}
\right]^\top.
\label{eq:features}
\end{equation}

Consider two i.i.d. questions with equal call costs and one
extra call to allocate. Let \(D=r_q(z\oplus\xi)-r_q(z)\) be
the signed increment for a question. Let \(X=(N,M,L)\) be
the unscaled answer count, normalized vote margin, and
latest-answer agreement in Equation~\eqref{eq:features}. For a
discrete summary \(W\) of \(X\), let \(g_W(w)=\mathbb E[D\mid W=w]\).
The optimal choice using \(W_1,W_2\) has value
\begin{equation}
 V(W)=\mathbb E\!\left[\max\{g_W(W_1),g_W(W_2)\}\right]
 \label{eq:feature-selection-value}
\end{equation}
in expected additional correct votes, or \(V(W)/2\) in batch accuracy.

\begin{proposition}[When a vote feature improves selection]
\label{prop:strict-feature-value}
Let \(W\) be a subset of the coordinates of \(X\) and
\(g(X)=\mathbb E[D\mid X]\). Then \(V(X)\ge V(W)\), with strict
inequality exactly when \(\operatorname{Var}(g(X)\mid W=w)>0\)
for some \(w\) with \(\Pr(W=w)>0\).
\end{proposition}

See Appendix~\ref{app:main-proofs} for the proof. At depth four,
latest-answer agreement distinguishes some \(2\)--\(2\) ties from
all-distinct votes, even though both have zero margin.

\begin{proposition}[Value of the three vote features]
\label{prop:three-vote-features}
In the same two-question setting, let each question have \(J\ge4\)
options and a uniform correct option. Given that option, votes are
independent with probability \(p\in(1/J,1)\) for the correct
option and \(e=(1-p)/(J-1)\) for each other option. Depth is
independent of the correct option and votes, with positive
probability at both four and five. Ties go to first arrival.
For each \(j\in\{1,2,3\}\),
\begin{equation}
 V(X)>V(X_{-j}),
 \label{eq:three-vote-features}
\end{equation}
where \(X_{-j}\) omits feature \(j\). If \(J=4\) and only depths
four and five occur, a linear score in \(X\) attains \(V(X)\)
for every \(p\in(1/4,1)\).
\end{proposition}

See Appendix~\ref{app:main-proofs} for the proof. In this one-call model, omitting any one of the three features lowers
the expected gain of the best selection rule, although other information
in the full vote history may also improve the choice.

\subsection{Learning gain and token cost}
\label{sec:features}

A ridge predictor estimates \(\Delta_q(1\mid z)\) directly as
\(\widehat\Delta_\theta(x)=\theta_0+\theta_{1:3}^{\top}x\),
where \(x=\phi(z)\). Training uses the signed change in vote
correctness from the next answer after each prefix
(Appendix~\ref{app:gain-training}). At test time the features
come from the answers observed so far.

For a prefix of length \(n\), let \(\bar p(z)\) and
\(\bar\ell(z)\) be its mean prompt and completion lengths. We
forecast the next call's token cost as
\begin{equation}
\widehat C_q(z)=
\max\!\left\{1,\bar p(z)+\frac{n\bar\ell(z)+8\mu}{n+8}\right\},
\label{eq:cost}
\end{equation}
where \(\mu\) is the mean completion length across stored training answers
(Appendix~\ref{app:length-prior-budget}). The predictor and
\(\mu\) are fitted once per training split and reused across budgets.

\subsection{Selecting and updating the next question}
\label{sec:controller}

At state \(s=(b,z_1,\ldots,z_Q)\), let \(m_q\) be the answer cap
for question \(q\). The controller admits calls that fit the
remaining budget \(b\) under the forecast,
\begin{equation}
\mathcal F(s)=
\{(q,1):1\le q\le Q,\ |z_q|<m_q,\
\widehat C_q(z_q)\le b\}.
\label{eq:forecast-action-set}
\end{equation}
Among calls whose estimated cost fits the remaining budget, the controller selects the question with the largest predicted signed gain per token.
\begin{equation}
\widehat a\in
\argmax_{(q,1)\in\mathcal F(s)}
\frac{\widehat\Delta_\theta(\phi(z_q))}{\widehat C_q(z_q)},
\label{eq:priority}
\end{equation}

\begin{figure*}[t]
\centering
\includegraphics[width=\textwidth]
    {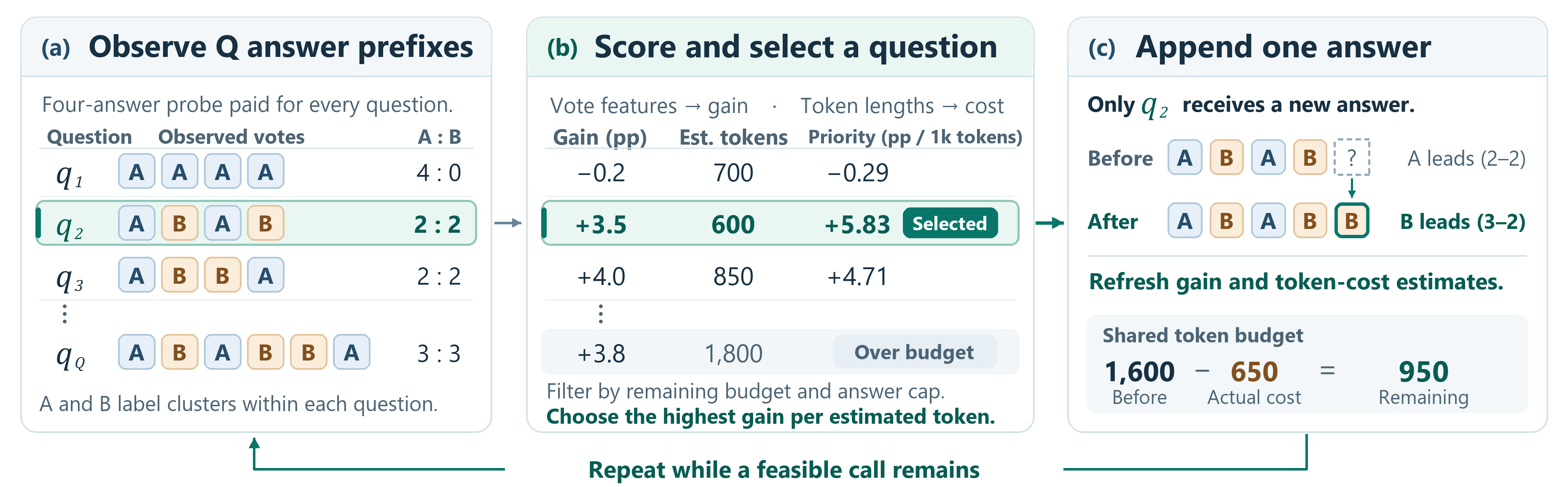}
\caption{
One step of dynamic allocation under a shared token budget.
(a) Observed answers define each question's vote prefix.
(b) The controller filters feasible calls and ranks them by predicted
signed gain per estimated token. (c) It appends one answer to the
selected prefix, deducts the realized token cost, and refreshes that
question's score. The values are illustrative, and pp denotes percentage
points. Reference answers are used for training labels and evaluation.
}
\label{fig:dynamic-allocation}
\end{figure*}

Ties follow question order. After each call we debit its realized
cost and refresh the selected prefix and score. Replay stops when
no call is admitted or after the first realized-cost overshoot.
The controller keeps sampling when eligible scores are all negative.
Reported costs include the probe and every executed call.
Figure~\ref{fig:dynamic-allocation} illustrates one step,
Algorithm~\ref{alg:controller} gives the full loop, and
Proposition~\ref{prop:local} bounds one-step selection error.

\section{Experimental Setup}
\label{sec:experiments}

\subsection{Answer pools and splits}

We study MATH and six additional answer pools. The MATH pool has
1,200 Level-4 and Level-5 questions with 64 responses per question
from Qwen2.5-1.5B-Instruct \citep{mathdata}. DeepMath, HARP, and
OlympiadBench use Qwen2.5-7B
\citep{deepmath103k,yue2024harp,he2024olympiadbench}.
BBH Logic, CMB Multi, and Zebra Small use Qwen2.5-1.5B under
a separate serving setup \citep{bbh,cmb,zebra}.
Appendix~\ref{app:data} documents the generator settings and
frozen grading rules.

\paragraph{Whole-pool transfer.}
We fit a single gain head and completion-length prior on all
eligible source questions. We exclude identified overlap from
the source and evaluate the entire target pool as one allocation
batch. Each route uses a common answer cap equal to the smaller
stored depth of the two pools. The policy observes the shared
four-answer probe and updates only from arrived target responses
and recorded usage. The target reference labels enter final
scoring. PETS-Online's bucket quotas use the retained source
questions, and the other baselines share the test answers,
terminal vote, and cost accounting. Appendix~\ref{app:transfer}
reports the retained source sizes and cap for each route.

\paragraph{Within-pool controls.}
The five-fold evaluation fits gains, completion-length priors,
and any calibration on the other four folds. Feature development
used MATH, HARP, and OlympiadBench, with one fold per pool
reserved. DeepMath was held out of feature selection
(Appendix~\ref{app:feature-width}). Both regimes use 100 paired
question-wise permutations of the stored answers. Each answer
stays paired with its measured prompt and completion lengths.

\begin{table*}[!t]
\centering
\small
\setlength{\tabcolsep}{1.3pt}
\caption{Whole-pool transfer at two accuracy targets per destination.
Costs are thousands of recorded tokens per target question.
Qwen2.5 gives the source and target generator sizes. Bold marks
the lowest cost estimate. The last column gives the three-feature
policy's savings relative to Uniform. PETS-Offline uses its token adapter,
and UAB Probe and Refresh use fixed and updated entropy,
respectively. Blend-ASC uses an answer-count budget. Three and Ten
use the same single-answer scheduler. Ten uses target-probe scaling
at test time.}
\label{tab:matched-benchmark}
\begin{tabular*}{\textwidth}{@{\extracolsep{\fill}}llrrrrrrrrrr@{}}
\toprule
& & & \multicolumn{8}{c}{Thousands of tokens per target question \(\downarrow\)} & \\
\cmidrule(lr){4-11}
 &  &  &  & \multicolumn{2}{c}{PETS} & \multicolumn{2}{c}{UAB}
 & & \multicolumn{2}{c}{Ours} & \\
\cmidrule(lr){5-6}\cmidrule(lr){7-8}\cmidrule(lr){10-11}
Direction & Qwen2.5 & Target & Uniform & Online & Offline & Probe & Refresh & \shortstack{Blend-\\ASC} & \shortstack{Ten\\(scaled)} & Three & \shortstack{Saving vs.\\Uniform} \\
\midrule
MATH \(\to\) DeepMath & 1.5B \(\to\) 7B & 58\% & 11.69 & 8.96 & 8.44 & 8.99 & 8.67 & 9.28 & 9.03 & \textbf{6.96} & 40.42\% \\
  &  & 59\% & 18.40 & 13.54 & 11.44 & 13.42 & 12.69 & 11.60 & 15.50 & \textbf{9.97} & 45.81\% \\
\addlinespace[1pt]
MATH \(\to\) HARP & 1.5B \(\to\) 7B & 30\% & 10.22 & 9.34 & 9.88 & 8.97 & 8.95 & 7.98 & 7.95 & \textbf{7.66} & 25.00\% \\
  &  & 31\% & 15.34 & 13.36 & 13.86 & 13.47 & 12.88 & 10.81 & 11.04 & \textbf{10.28} & 32.98\% \\
\addlinespace[1pt]
MATH \(\to\) OlympiadBench & 1.5B \(\to\) 7B & 46\% & 6.72 & 5.97 & 6.27 & 5.77 & 5.74 & 5.91 & 5.24 & \textbf{5.17} & 23.08\% \\
  &  & 47\% & 8.31 & 7.38 & 7.97 & 6.91 & 6.94 & 6.64 & 6.40 & \textbf{6.03} & 27.45\% \\
\addlinespace[1pt]
MATH \(\to\) BBH Logic & 1.5B \(\to\) 1.5B & 36\% & 6.75 & 5.56 & \textbf{4.91} & 6.08 & 6.19 & 6.77 & 4.93 & 5.44 & 19.34\% \\
  &  & 36.5\% & 13.38 & 11.84 & \textbf{6.95} & 11.72 & 9.95 & 9.30 & 8.26 & 8.45 & 36.82\% \\
\addlinespace[1pt]
MATH \(\to\) CMB Multi & 1.5B \(\to\) 1.5B & 11.5\% & 5.91 & 5.80 & 11.13 & 5.77 & 5.58 & 5.14 & 5.20 & \textbf{4.48} & 24.19\% \\
  &  & 12\% & 8.23 & 7.83 & 13.25 & 7.90 & 7.57 & 6.55 & 7.35 & \textbf{6.37} & 22.55\% \\
\addlinespace[1pt]
MATH \(\to\) Zebra Small & 1.5B \(\to\) 1.5B & 43\% & 11.02 & 13.33 & 9.41 & 12.47 & 11.01 & 11.50 & \textbf{5.90} & 7.70 & 30.18\% \\
  &  & 43.5\% & 17.44 & 22.04 & 15.58 & 20.42 & 18.52 & 17.10 & \textbf{7.78} & 11.59 & 33.53\% \\
\midrule
DeepMath \(\to\) MATH & 7B \(\to\) 1.5B & 42\% & 12.43 & 11.50 & 12.25 & 11.23 & 11.02 & 9.60 & 10.45 & \textbf{8.39} & 32.47\% \\
  &  & 43\% & 14.47 & 13.22 & 14.46 & 13.15 & 12.80 & 11.39 & 13.37 & \textbf{9.47} & 34.57\% \\
\addlinespace[1pt]
HARP \(\to\) MATH & 7B \(\to\) 1.5B & 42\% & 12.43 & 11.50 & 12.89 & 11.24 & 11.04 & 9.97 & 9.99 & \textbf{8.47} & 31.82\% \\
  &  & 43\% & 14.47 & 13.25 & 15.17 & 13.14 & 12.80 & 11.88 & 12.22 & \textbf{9.41} & 34.97\% \\
\addlinespace[1pt]
OlympiadBench \(\to\) MATH & 7B \(\to\) 1.5B & 42\% & 12.43 & 11.42 & 12.63 & 11.23 & 11.02 & \textbf{9.97} & 11.05 & 10.42 & 16.15\% \\
  &  & 43\% & 14.47 & 13.20 & 14.92 & 13.14 & 12.80 & \textbf{11.88} & 22.77 & 12.48 & 13.73\% \\
\addlinespace[1pt]
BBH Logic \(\to\) MATH & 1.5B \(\to\) 1.5B & 42\% & 12.43 & 12.15 & 11.45 & 11.20 & 10.97 & 9.43 & 20.62 & \textbf{8.67} & 30.29\% \\
  &  & 43\% & 14.47 & 14.37 & 13.29 & 13.15 & 12.78 & 11.36 & 23.49 & \textbf{9.91} & 31.50\% \\
\addlinespace[1pt]
CMB Multi \(\to\) MATH & 1.5B \(\to\) 1.5B & 42\% & 12.43 & 12.74 & 11.55 & 11.21 & 10.98 & 9.43 & 9.25 & \textbf{8.33} & 32.99\% \\
  &  & 43\% & 14.47 & 14.77 & 13.40 & 13.15 & 12.77 & 11.36 & 11.20 & \textbf{9.56} & 33.95\% \\
\addlinespace[1pt]
Zebra Small \(\to\) MATH & 1.5B \(\to\) 1.5B & 42\% & 12.43 & 12.15 & 11.57 & 11.21 & 10.98 & 9.43 & 26.65 & \textbf{8.51} & 31.51\% \\
  &  & 43\% & 14.47 & 14.16 & 13.44 & 13.15 & 12.78 & 11.36 & 29.13 & \textbf{9.98} & 31.03\% \\
\bottomrule
\end{tabular*}
\end{table*}

\subsection{Baselines}

\paragraph{Uniform.}
Uniform gives every question the same number of responses and returns
the common terminal vote. It is the fixed-count reference for
computing the accuracy--token curve.

\paragraph{PETS.}
\emph{PETS-Online} buckets questions by the vote pattern of the first
four answers and assigns count quotas calibrated to expected token
use on training questions \citep{pets}.
\emph{PETS-Offline} updates a posterior as answers arrive and ranks
questions by the unweighted optimistic knowledge gradient (OKG).
Its token adapter ranks OKG per predicted token and uses the common
admission and stopping rules. We also evaluate its answer-count
budget (Appendix~\ref{app:pets}).

\paragraph{UAB.}
Let \(H_q\) be the entropy of the four-answer probe's cluster
frequencies, normalized by \(\log 4\) (Appendix~\ref{app:uab}).
UAB sets its coverage parameter \(p_q=\exp(-H_q)\). With
\(n_q=|z_q|\) observed answers, the adapter ranks
\(p_q(1-p_q)^{n_q}\) per predicted token. The parameter \(p_q\) stays
fixed, while \(n_q\) and the cost forecast update as answers arrive. UAB-refresh recomputes \(p_q\)
from the observed vote distribution after each new answer. Both
variants share the cost-based admission and stopping rules and the
terminal vote with the learned policy (Appendix~\ref{app:uab}).

\paragraph{Blend-ASC.}
We reconstruct the dynamic rank mixture of \citet{blendasc}
from the published equations. Blend-ASC allocates a fixed number
of answers per evaluation batch. We use the common probe and
compute committed prompt and completion tokens from its selected
responses. The comparisons use the
same held-out folds within each pool and one target batch in transfer.
Appendix~\ref{app:blend} gives the baseline replay settings. We do not run Adaptive-Consistency separately because Blend-ASC contains it as a component and reports dominating it.
 
\subsection{Token cost at a common accuracy}
\label{sec:benchmark}

All methods in each comparison use the same nominal depths and
accuracy targets. We measure realized prompt and completion tokens,
including the probe and any final overshoot. Budgets and depth
grids are specified in Appendices~\ref{app:length-prior-budget}
and~\ref{app:metrics}.

For target accuracy \(\alpha\), \(T_j(\alpha)\) is the mean
tokens per question where method \(j\)'s curve first reaches the
target in increasing realized-cost order. We interpolate between
adjacent points and omit estimates when there is no supported
crossing. The allocator's percentage saving relative to \(j\) is
\(100[1-T_{\rm alloc}(\alpha)/T_j(\alpha)]\).
We use pointwise 95\% intervals from a paired question bootstrap
(Appendix~\ref{app:metrics}).

\section{Results and Analysis}
\label{sec:results}

\subsection{Adaptive allocation reduces token cost}

\begin{figure*}[!t]
\centering
\includegraphics[width=\textwidth]{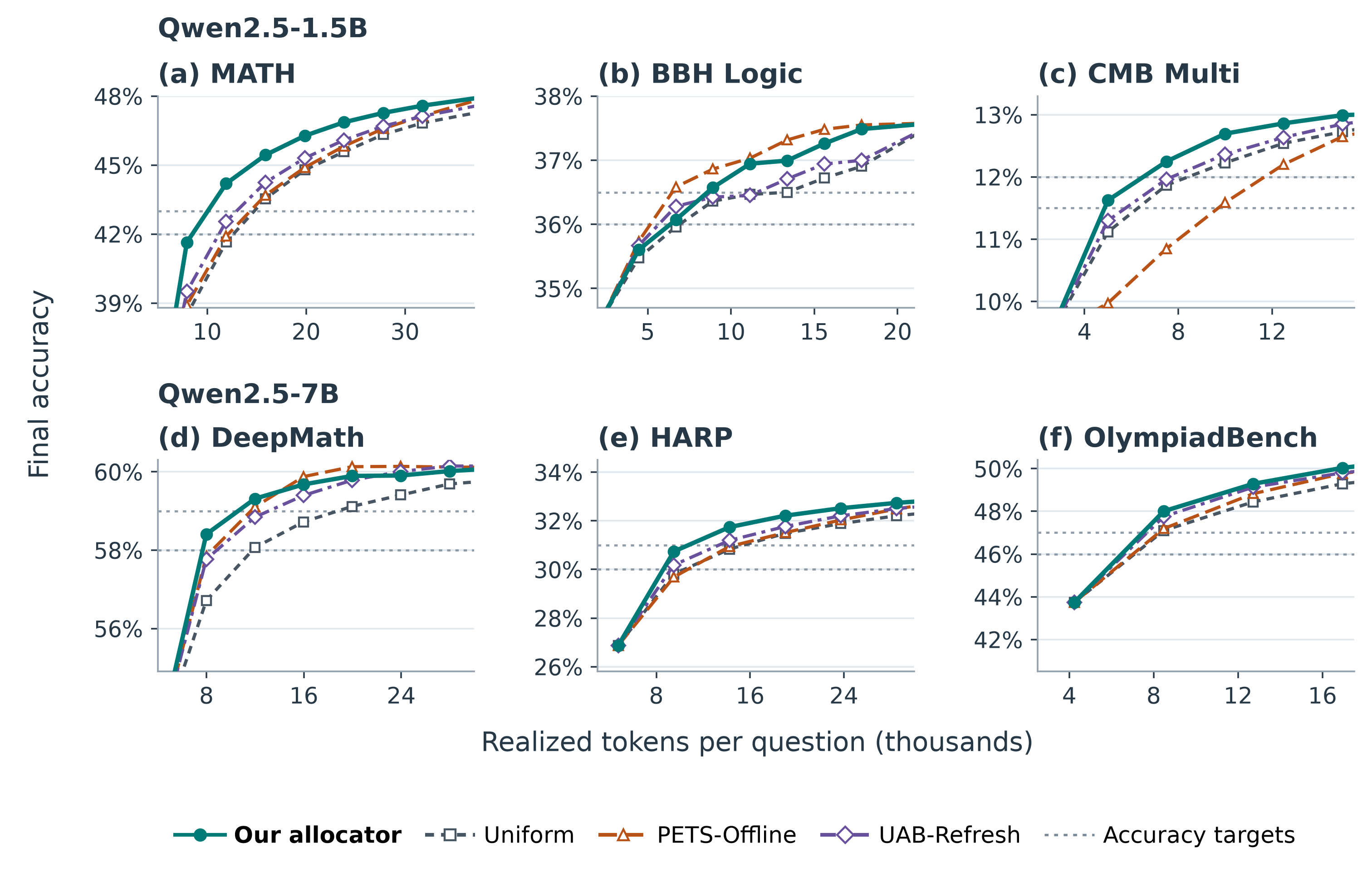}
\caption{Within-pool five-fold replay on six benchmarks with
Qwen2.5-1.5B and Qwen2.5-7B over 100 shared arrival paths. Each
marker shows mean final vote
accuracy and realized prompt plus completion tokens per question
at a measured operating point. Lines join measured points. PETS-Offline
uses the token adapter. Dotted guides mark the matched-accuracy
targets. The displayed ranges differ by pool.}
\label{fig:math-fivefold-cost-accuracy}
\end{figure*}

\begin{figure*}[!t]
\centering
\includegraphics[width=\textwidth]{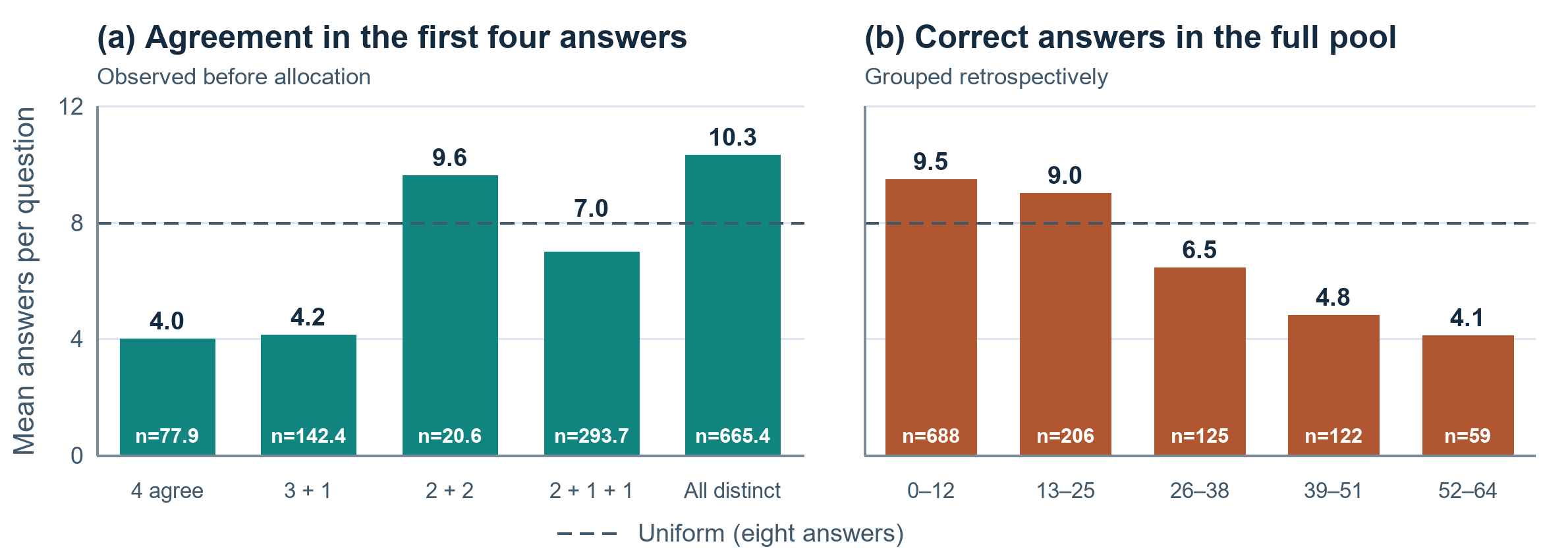}
\caption{Mean responses per question on the five held-out MATH folds
at nominal depth eight over 100 shared arrival paths. The dashed line
marks Uniform's eight responses per question. The left panel groups
probes by the frequency pattern of their first four cluster IDs.
The right panel groups questions retrospectively by the number of
correct responses in each full 64-answer pool. Counts inside bars are
mean questions per path. Response counts include the probe.}
\label{fig:math-allocation-mechanism}
\end{figure*}

Figure~\ref{fig:math-fivefold-cost-accuracy} shows final vote
accuracy versus realized tokens per question for six of the seven
pools evaluated by five-fold replay. Across all seven pools, giving
equal weight to the two matched-accuracy targets per pool, the
allocator saves an estimated \(22.4\%\) of tokens relative to Uniform,
\(10.7\%\) relative to PETS-Offline, \(12.2\%\) relative to UAB-refresh,
and \(8.5\%\) relative to Blend-ASC. Savings relative to Uniform range
from \(5.9\%\) to \(43.6\%\).

On MATH at \(42\%\) accuracy, the allocator uses 8,493 tokens per
question, saving \(32.8\%\) relative to Uniform and \(29.9\%\)
relative to PETS-Offline. On two 7B pools, the savings relative to
Uniform are \(34.8\%\) on DeepMath at \(58\%\) accuracy and
\(30.5\%\) on HARP at \(31\%\) accuracy.

\hyperref[tab:within-costs]{Table~\ref*{tab:within-costs} in
Appendix~\ref*{app:within-pool-costs}} gives the within-pool comparisons
for all seven pools. The appendix also reports results for
\hyperref[app:batch-size]{smaller batches}.

\subsection{How updating votes changes allocation}
\label{sec:allocation-mechanism}

\hyperref[tab:refresh-cost]{Table~\ref*{tab:refresh-cost} in
Appendix~\ref*{app:prefix-refresh}} compares live and frozen vote
inputs at matched accuracy. Both policies continue to update sample count
and the token-cost estimate. The frozen-input control holds vote
margin and latest-answer agreement at their four-answer probe values
and refits the gain predictor using those frozen inputs. With live
vote inputs, the allocator uses \(22.0\%\) fewer tokens to reach
\(42\%\) accuracy on MATH and \(22.9\%\) fewer to reach \(58\%\)
on DeepMath.

Figure~\ref{fig:math-allocation-mechanism} shows where the live
allocator spends its budget on MATH. Questions with four matching
probe votes receive 4.0 answers on average, compared with 9.6 for
\(2\)--\(2\) splits and 10.3 for all-distinct votes. Questions with
0--12 correct responses in the full pool receive 9.5 answers on
average, compared with 4.1 for those with 52--64. We form these
full-pool groups after replay. The scheduler uses the observed
prefixes and forecast costs.

On MATH, DeepMath, HARP, and OlympiadBench, the share of Uniform
prefixes where one more answer could change or establish the
leader declines at each of the tested depths \(4,8,16,32\)
(Table~\ref{tab:one-vote-pivot}).

Freezing the entire gain prediction at the probe raises the
matched-accuracy cost from 8,493 to 19,106 tokens per question on MATH
and from 7,686 to 15,568 on DeepMath. The signed target matters less
than refreshing: relative to a predictor trained on corrections alone,
it saves \(0.9\%\) to \(4.7\%\) of tokens across the eight targets in
Table~\ref{tab:component-controls}, and the difference is not
significant on DeepMath (Appendix~\ref{app:feature-width}).

\subsection{Token savings transfer across answer pools and model sizes}
\label{sec:transfer}

We fit the predictor on the source pool and keep its coefficients
and completion prior fixed on the target. Target votes and response
lengths update the predictions and cost estimates. Giving equal
weight to the two matched-accuracy targets in each of the twelve
directions, the allocator saves \(29.8\%\) relative to Uniform,
\(23.9\%\) relative to PETS-Offline, \(19.7\%\) relative to
UAB-refresh, and \(12.7\%\) relative to Blend-ASC (Table~\ref{tab:matched-benchmark}). The savings versus
Uniform are positive at all 24 points, with both pointwise paired
intervals above zero in eleven directions
(Appendix~\ref{app:transfer}). MATH (1.5B) to DeepMath
(7B) saves \(40.4\%\) relative to Uniform at \(58\%\) accuracy.
The reverse route saves \(32.5\%\) at \(42\%\). PETS-Offline uses fewer
tokens at both MATH-to-BBH targets, and Blend-ASC uses fewer at
both OlympiadBench-to-MATH targets.

\subsection{More features do not guarantee better allocation}
\label{sec:feature-ablation}

We add seven vote and length summaries to the gain predictor and
hold the signed target, scheduler, cost forecast, and final vote
fixed. At matched accuracy, the three-feature predictor uses fewer
tokens at 20 of the 24 transfer targets, including both targets
in ten of the twelve directions (Table~\ref{tab:matched-benchmark}).
It also uses fewer tokens at 12 of the 14 within-pool targets
(Table~\ref{tab:within-costs}). For example, the three-feature
predictor reaches \(58\%\) on DeepMath at 7.69 thousand tokens per
question, compared with 8.59 thousand for the ten-feature predictor.

Proposition~\ref{prop:strict-feature-value} assumes exact conditional
gains. Our scheduler ranks fitted gains per token
(Equation~\eqref{eq:priority}), so a feature can lower average error
while worsening the ranking that determines the next call.

\begin{proposition}[Prediction error and allocation quality]
\label{prop:prediction-allocation}
There are joint distributions of observed features and signed gains
for which the following holds for every \(Q\ge2\). With \(Q\) i.i.d.\
candidates of equal call cost and one call to allocate, adding one
feature to a population linear least-squares predictor strictly
reduces both its mean squared prediction error and the expected
true gain of greedy selection.
\end{proposition}

When the added feature changes the selected question, the effect
on allocation is weighted by the true gain gap between the two
choices. Appendix~\ref{app:main-proofs} gives an exact two-candidate
identity and a construction for arbitrary \(Q\).

Table~\ref{tab:component-controls} compares feature add-backs and
independently tuned ridge predictors at matched accuracy. The tuned
three-feature predictor uses fewer tokens than the tuned ten-feature
predictor at all eight targets. Appendix~\ref{app:feature-width}
reports the reserved-fold check and the held-out MSE comparison.
The ten-feature head has slightly lower MSE in four within-pool
comparisons where it uses more tokens at both accuracy targets.

\section{Discussion}
\label{sec:discussion}

Frozen replay measures accuracy and token use. Latency and
throughput require live evaluation. Paired intervals condition
on the fitted models and stored paths. Routes with a common
destination reuse questions. DeepMath and the reserved
folds check the feature choice on held-out questions.

\section{Conclusion}

We allocate generation tokens by predicting the signed marginal gain of
the next answer from three observed prefix features and spending each
sample where its gain per token is highest. The view is
decision-focused: with exact gains more features cannot hurt, but with
fitted gains a lower-MSE predictor can be a worse allocator, and three
features beat ten on 20 of the 24 transfer targets. Across 24
matched-accuracy comparisons in twelve directions, the policy saves
\(29.8\%\) of tokens relative to uniform sampling, \(23.9\%\) relative to
PETS-Offline, \(19.7\%\) relative to UAB-refresh, and \(12.7\%\) relative to Blend-ASC. It transfers
from 1.5B to 7B without refitting. 

\section*{Impact Statement}

Offline workloads such as annotation and distillation often process
many prompts under a shared budget. Allocating samples across prompts
can reduce the cost of reaching a target accuracy or allow more prompts
to be processed for the same expenditure. Generating fewer tokens may
also reduce electricity use, although the energy savings depend on
hardware utilization and batching. Our experiments measure token use
directly. When the outputs serve as training labels, questions whose
early answers agree still warrant occasional review, since agreement
can conceal a shared error.

\section*{AI Disclosure Statement}
Generative AI tools were used solely to assist with language polishing and to improve the clarity,
grammar, and readability of author-written text. They were not used to generate research ideas, design
the methodology or experiments, derive mathematical claims, or interpret experimental results. All
AI-assisted edits were carefully reviewed and verified by the authors, who take full responsibility for
the final content of the paper.

\section*{Acknowledgements}

Research support from the National Key R\&D Program of China
(2022YFA1007900), the Scientific Research Innovation Capability Support
Project for Young Faculty (SRICSPYF-ZY2025170), the National Natural
Science Foundation of China (72342004), the Fundamental Research Funds
for the Central Universities (Peking University), and the Yinhua
Education Foundation is gratefully acknowledged.

\bibliographystyle{icml2026}
\bibliography{main-three-features-references}
\clearpage
\appendix
\onecolumn
\raggedbottom
\renewcommand{\floatpagefraction}{0.80}

\noindent
\textbf{Appendix guide.}
Model and proofs (Appendix~\ref{app:theory}),
data and prompts (Appendices~\ref{app:data} and~\ref{app:prompts}),
replay protocol (Appendix~\ref{app:protocol}),
feature selection and gain controls (Appendix~\ref{app:feature-width}),
and additional evaluations (Appendix~\ref{app:results}).

\section{Detailed Mathematical Formulation and Proofs}
\label{app:theory}

\subsection{Budget-constrained sequential allocation}

For the hard-budget objective in Section~\ref{sec:model}, the initial
remaining budget is \(b_0=B-C_{\mathrm{init}}\ge0\). Let
\(a=(q,k)\) request \(k\in\mathcal K\subseteq\mathbb N_{>0}\) answers
and let \(\xi\) contain these answers and their token lengths.
Assume the conditional law of \(\xi\) given the revealed history
and chosen action is \(P(\cdot\mid s,a)\). Appending \(\xi\) to \(z_q\)
gives the state transition \(s_{t+1}=F(s_t,a_t,\xi_t)\), with
\begin{equation}
 F(s,(q,k),\xi)=
 \bigl(b-C_q(k\mid z_q,\xi),z_1,\ldots,z_q\oplus\xi,\ldots,z_Q\bigr).
\label{eq:allocation-transition}
\end{equation}
For \(n=|z_q|\), the realized token cost is
\[
 C_q(k\mid z_q,\xi)=\sum_{j=n+1}^{n+k}(p_{qj}+\ell_{qj}),
\]
where \(p_{qj}\) and \(\ell_{qj}\) are the prompt and completion lengths.
In Equation~\eqref{eq:objective}, \(C_t=C_{q_t}(k_t\mid z_{q_t,t},\xi_t)\).

With the answer cap \(m_q\) from Section~\ref{sec:controller}, the
hard-budget action set is
\begin{equation}
\begin{split}
 \mathcal A(s)=\bigl\{(q,k):\ &q\in\{1,\ldots,Q\},\ k\in\mathcal K,\
             |z_q|+k\le m_q,\\[-2pt]
             &\Prb(C_q(k\mid z_q,\xi)\le b\mid s,(q,k))=1\bigr\},
\end{split}
\label{eq:hard-action-set}
\end{equation}
The optimal value satisfies the Bellman recursion
\begin{equation}
 V(s)=
 \max\left\{
 R(s),\
 \max_{a\in\mathcal A(s)}
 \E\!\left[V\bigl(F(s,a,\xi)\bigr)\mid s,a\right]
 \right\}.
\label{eq:recursion}
\end{equation}
Stopping gives \(R(s)\), so \(V(s)=R(s)\) if \(\mathcal A(s)=\varnothing\).
The expectation uses the joint law of the new answers and their costs.

\subsection{Approximation I: state compression and token-cost prediction}

\subsubsection{Vote order and feature construction}
\label{app:vote}

Online clustering fixes cluster IDs in arrival order. Usable clusters
follow the vote order in Section~\ref{sec:vote-changes}, with the
abstention bucket ranked last. In Equation~\eqref{eq:features},
\(c_{(2)}\) is the abstention count if exactly one usable cluster and
the bucket are present. When every response abstains, the bucket is
the sole ranked cluster for feature computation. Latest-answer
agreement follows the same ranking. In fitting and replay, the depth
input \(n/32\) can exceed one.

\subsubsection{Completion-length prior and budget accounting}
\label{app:length-prior-budget}

For the training questions \(\mathcal T\), let \(m_r\) be the number of
stored answers for question \(r\). Let \(\ell_{rj}\) denote the
completion length of its \(j\)th answer. The prior in
Equation~\eqref{eq:cost} is
\begin{equation}
 \mu_{\mathcal T}=
 \frac{\sum_{r\in\mathcal T}\sum_{j=1}^{m_r}\ell_{rj}}
      {\sum_{r\in\mathcal T}m_r}.
\label{eq:completion-prior}
\end{equation}
The prior contributes eight pseudo-observations. In transfer, it is
computed on the retained source questions. Target prefix means use
the observed target lengths in raw token units.

At nominal depth \(d\), let \(T\) be the held-out question set in a
within-pool fold. Let \(\bar c_{\mathcal T}\) be the mean
prompt-plus-completion cost per stored answer over \(\mathcal T\),
formed as in \eqref{eq:completion-prior} with \(p_{rj}+\ell_{rj}\)
in the numerator. The nominal within-pool budget is
\begin{equation}
 B_T(d)=\operatorname{round}\bigl(d\,|T|\,\bar c_{\mathcal T}\bigr).
\label{eq:fold-budget}
\end{equation}
For transfer, \(T\) is the full target pool. The observed four-answer
probes set one budget for all target questions on path \(h\),
\begin{equation}
 B_{T,h}(d)=
 \operatorname{round}\!\left(
  \frac{d}{4}\sum_{q\in T}\sum_{j=1}^{4}
          (p_{qj}^{(h)}+\ell_{qj}^{(h)})
 \right).
\label{eq:target-probe-budget}
\end{equation}

\subsection{Approximation II: marginal-gain learning and greedy allocation}
\label{app:gain-training}

At state \(s\), define the conditional signed gain of \(a=(q,k)\) by
\begin{equation}
 \Delta(s,a)=
 \E\!\left[r_q(z_q\oplus\xi)-r_q(z_q)\mid s,a\right].
\label{eq:state-gain}
\end{equation}
For the one-answer action under a question-local response law,
\(\Delta(s,(q,1))=\Delta_q(1\mid z_q)\) from Equation~\eqref{eq:truegain}.
Its estimate is \(\widehat\Delta(s,(q,1))=\widehat\Delta_\theta(\phi(z_q))\).
With \(s'=F(s,a,\xi)\), the gain from an admissible action in
Equation~\eqref{eq:recursion} includes immediate and continuation gains.
\[
\E[V(s')\mid s,a]-R(s)
=\frac{\Delta(s,a)}{Q}+\E[V(s')-R(s')\mid s,a].
\]
The greedy rule uses the first term as a surrogate for the value
of sampling.

\paragraph{Training examples and predictor.}
For each training question, let \(z_{q,n}^{(h)}\) be the first \(n\)
answers on shuffled path \(h\in\{1,\ldots,4\}\).
At even prefix lengths \(n\ge4\) with \(n+1\le m_q\), the training
feature and target are
\[
 \begin{aligned}
  x_{q,n}^{(h)}&=\phi(z_{q,n}^{(h)}),\\
  y_{q,n}^{(h)}&=r_q(z_{q,n+1}^{(h)})-r_q(z_{q,n}^{(h)}).
 \end{aligned}
\]
Replay may also visit odd depths.

Let \(X\) have rows \([1,\,(x_{q,n}^{(h)})^\top]\), and let \(y\)
collect the corresponding targets. The ridge solution is
\begin{equation}
 \widehat\theta=
 \bigl(X^\top X+\operatorname{diag}(0,10,10,10)\bigr)^{-1}X^\top y .
\label{eq:ridge-solution}
\end{equation}
The implementation solves the linear system without enforcing
the zero-gain condition in Section~\ref{sec:signed-gain}.
Algorithm~\ref{alg:controller} can reuse cached scores by rechecking
their forecast costs against the updated budget.

\begin{algorithm}[H]
\caption{Greedy allocation under a shared token budget}
\label{alg:controller}
\begin{algorithmic}[1]
\STATE Observe and charge four answers per question to obtain \(s\).
\WHILE{\(\mathcal F(s)\ne\varnothing\)}
 \STATE Select \(\widehat a=(q,1)\) by Equation~\eqref{eq:priority}.
 \STATE Observe the answer and debit its realized token cost.
 \STATE Append the answer to \(z_q\) and refresh the selected score.
\ENDWHILE
\STATE Return the representative answer of each terminal vote.
\end{algorithmic}
\end{algorithm}

\subsection{Accuracy and selection guarantees}
\label{app:accuracy-selection}

\begin{proposition}[Accumulation of signed gains]
\label{prop:telescoping}
For a nonanticipating policy \(\pi\) with bounded stopping step
\(\tau\), let
\(G_\pi=\E_\pi[R(s_\tau)-R(s_0)]\) be its expected accuracy gain
over the probe. Then \(G_\pi\) satisfies
Equation~\eqref{eq:accumulated-gain}.
Let \(\widehat\Delta(s,a)\) be a predicted signed gain. If
\(\lvert\widehat\Delta(s_t,a_t)-\Delta(s_t,a_t)\rvert\le\varepsilon_g\)
almost surely at every executed action, for a constant
\(\varepsilon_g\ge0\), then
\begin{equation}
 \left|G_\pi-\frac{1}{Q}\E_\pi\!\left[\sum_{t=0}^{\tau-1}
                       \widehat\Delta(s_t,a_t)\right]\right|
 \le \frac{\varepsilon_g\,\E_\pi[\tau]}{Q}.
\label{eq:accumulated-gain-error}
\end{equation}
\end{proposition}

\begin{proof}[Proof of Proposition~\ref{prop:telescoping}]
At each executed step only the selected prefix changes, so
\[
 Q\bigl(R(s_{t+1})-R(s_t)\bigr)
 =r_{q_t}(z_{q_t,t}\oplus\xi_t)-r_{q_t}(z_{q_t,t}).
\]
Condition on the revealed history through the stop or sample decision,
including \(a_t\) when sampling. The event \(\{t<\tau\}\) is known
at this point, and the conditional expectation of the right-hand side
on that event is \(\Delta(s_t,a_t)\) under the state transition law.
Take both contributions to be zero after stopping. The finite bank
bounds the number of calls by \(\sum_q(m_q-4)\), so taking expectations
and summing over this fixed horizon telescopes the reward differences
and gives Equation~\eqref{eq:accumulated-gain}. The triangle inequality
bounds the accumulated gain prediction error by
\(\varepsilon_g\tau\) on each trajectory. Taking expectations and dividing
by \(Q\) gives Equation~\eqref{eq:accumulated-gain-error}.
\end{proof}

\begin{proposition}[One-step selection error]
\label{prop:local}
Fix a state \(s\) with \(\mathcal F(s)\ne\varnothing\) and let
\(\bar C(s,a)=\E[C_q(1\mid z_q,\xi)\mid s,a]\) be the expected
cost of \(a=(q,1)\). Suppose every \(a\in\mathcal F(s)\) has
\(\bar C(s,a)\ge C_{\min}>0\), gain error \(\lvert\widehat\Delta(s,a)-\Delta(s,a)\rvert\le\varepsilon_g\),
and relative cost error
\(\lvert\widehat C(s,a)-\bar C(s,a)\rvert/\bar C(s,a)\le\rho\)
for \(0\le\rho<1\). The action \(\widehat a\) from
Equation~\eqref{eq:priority} satisfies
\begin{equation}
\begin{aligned}
 \max_{a\in\mathcal F(s)}\frac{\Delta(s,a)}{\bar C(s,a)}
 -\frac{\Delta(s,\widehat a)}{\bar C(s,\widehat a)}
 \le\frac{2(\varepsilon_g+\rho)}{(1-\rho)C_{\min}}.
\end{aligned}
\label{eq:local-ratio-error}
\end{equation}
\end{proposition}

\begin{proof}[Proof of Proposition~\ref{prop:local}]
Equation~\eqref{eq:priority} maximizes the predicted ratio over
\(\mathcal F(s)\). The reward difference is in \(\{-1,0,1\}\), so
\(\lvert\Delta(s,a)\rvert\le1\). The cost condition gives
\(\widehat C(s,a)\ge(1-\rho)\bar C(s,a)\).
For each admitted action, the absolute difference between the
predicted and true gain-to-cost ratios is at most
\[
 \frac{|\widehat\Delta(s,a)-\Delta(s,a)|}{\widehat C(s,a)}
 +\frac{|\Delta(s,a)|\,|\widehat C(s,a)-\bar C(s,a)|}
       {\widehat C(s,a)\bar C(s,a)}
 \le\frac{\varepsilon_g+\rho}{(1-\rho)C_{\min}} .
\]
Compare the true maximizer and \(\widehat a\) through their predicted
ratios. Each ratio contributes at most one such error term, which
gives Equation~\eqref{eq:local-ratio-error}.
\end{proof}

The ratio guarantee concerns the current action set. For example,
suppose two unit-cost calls remain. One question has probability
\(0.4\) of a correction on the first call and zero further expected
gain. A second question's wrong leader remains the winner under the tie rule
after one new vote for the correct cluster and loses after a second.
If both new votes arrive with probability one, the first-step gain
on that question is zero and allocating both calls to it corrects
one question. This is the continuation value accounted for by
Equation~\eqref{eq:recursion}.

\subsection{Proofs of the main-text propositions}
\label{app:main-proofs}

\begin{proof}[Proof of Proposition~\ref{prop:strict-feature-value}]
Let \(G_i=g(X_i)\) and \(\mu_i=g_W(W_i)\). By independence,
\(\E[G_i\mid W_1,W_2]=\mu_i\). The identity
\(2\max\{u,v\}=u+v+|u-v|\) gives
\[
 2\bigl(V(X)-V(W)\bigr)
 =\E\!\left[\E[|G_1-G_2|\mid W_1,W_2]-|\mu_1-\mu_2|\right]\ge0
\]
by conditional Jensen. If an atom \(w\) has positive conditional
variance, then \(W_1=W_2=w\) has positive probability. There
\(\mu_1=\mu_2\) and the conditionally i.i.d.\ gains differ with
positive probability, making the bracket strictly positive.
Conversely, zero variance at every atom of the discrete \(W\)
gives \(g(X)=g_W(W)\) almost surely and hence equality.
\end{proof}

\begin{proof}[Proof of Proposition~\ref{prop:three-vote-features}]
Let \(c_i\) be the vote counts, \(c=\max_i c_i\), \(k\) the number
at that maximum, and \(t=p/e>1\). At fixed depth \(N\), the uniform
prior and likelihood \(p^{c_i}e^{N-c_i}\) give posterior
\(w_i=t^{c_i}/\sum_h t^{c_h}\). The current plurality vote has
posterior correctness \(w=\max_i w_i\).

For next vote \(u\), the updated plurality picks an option of
maximal posterior. The joint probability of vote \(u\) and a
correct new choice is \(\max\{p w_u,\max_{i\ne u}e w_i\}\).
This is \(p w\) for \(c_u=c\) and \(e w\) otherwise, since
\(p w_u\le e w\) in the latter case and an existing leader
attains \(e w\). Summing over \(u\) and subtracting \(w\) gives
\begin{equation}
 \Delta(\mathbf c)=[kp+(J-k)e-1]w=(k-1)(p-e)w.
 \label{eq:categorical-feature-gain}
\end{equation}
By Proposition~\ref{prop:strict-feature-value}, each feature
contributes strictly if varying it alone changes
\(g(X)=\E[\Delta(\mathbf c)\mid X]\) on positive-probability states.

At zero margin, the repeated-vote patterns at \(n=4,5\) are
\(2{:}2\) and \(2{:}2{:}1\), with respective gains \(T_n\) below.
The other pattern has \(n\) distinct votes and gain \(S_n\) if
\(J\ge n\). By Equation~\eqref{eq:categorical-feature-gain},
\[
 T_n=\frac{(p-e)t^2}{2t^2+(n-4)t+J-n+2},\qquad
 S_n=\frac{(n-1)(p-e)t}{nt+J-n}\quad(J\ge n).
\]
The repeated patterns admit both values of \(L\). With all
votes distinct, the first vote leads, so \(L=0\). Each permissible
ordering at these depths has positive probability.

\emph{Depth.} Fix \(M=0,L=1\). Then
\(g(4,0,1)=T_4>T_5=g(5,0,1)\) since the denominator grows by \(t-1\).

\emph{Vote margin.} Fix \(N=4,L=1\). Zero margin gives \(T_4>0\).
Margin \(1/2\) gives \(3{:}1\) and zero gain by
Equation~\eqref{eq:categorical-feature-gain}.

\emph{Latest-answer agreement.} For \(J\ge n\), let \(\lambda_n>0\)
be the all-distinct probability given \(N=n,M=0,L=0\). Then
\(g(n,0,0)-g(n,0,1)=\lambda_n(S_n-T_n)\). Cross-multiplication
gives the sign of \(S_n-T_n\) as the sign of \(A_n(t)\), with
\[
 A_4(t)=2t^2+(4-J)t+3J-6,\qquad
 A_5(t)=A_4(t)+t^2+5t+J-6.
\]
If \(A_4(t)\ne0\), take \(n=4\). Otherwise \(J\ge5\), since
\(A_4(t)=2t^2+6>0\) for \(J=4\), and \(A_5(t)>0\), so take \(n=5\).
These comparisons establish Equation~\eqref{eq:three-vote-features}.

For \(J=4\) and \(N\in\{4,5\}\), we have \(S_4>T_4>T_5>0\) and
the all-distinct pattern is impossible at depth five. Thus
\[
 g(4,0,0)>g(4,0,1)>g(5,0,0)=g(5,0,1)>0.
\]
Positive margins have zero expected gain. The score \(-N-10M-L/2\)
assigns the listed states \(-4,-4.5,-5,-5.5\), respectively, and
is at most \(-6.5\) when \(M\ge1/N\). It preserves every strict
gain comparison, so maximizing it attains \(V(X)\).
\end{proof}

\begin{proof}[Proof of Proposition~\ref{prop:prediction-allocation}]
Write \(\mathcal R(f)=\E[(D-f)^2]\) for the prediction risk of a
single candidate. For a batch of \(Q\) candidates, let \(V_Q(f)\)
be the expected true gain of the candidate with highest predicted
gain under \(f\), breaking ties by candidate order.

Choose constants \(0<b<a<7b/6<1\). Each candidate independently
has observed type \(A\) or \(B\), with type \(B\) having probability
\(p_B\). In type \(A\), the added feature \(U\) is zero and the
conditional mean \(g\) of the signed gain \(D\) is \(a\).
In type \(B\), \(U\) is uniform on \(\{-1,0,1\}\), with \(g\)
equal to \(0,b,b\), respectively. We may take \(D\in\{0,1\}\)
with conditional probability \(g\) of being one.

The old population least-squares fit \(f_0\), using an intercept
and a type indicator, predicts \(a\) on type \(A\) and \(2b/3\)
on type \(B\). The new fit \(f_1\) adds \(U\). Since
\(\E[U\mid\mathrm{type}]=0\), the added feature is orthogonal
to both old regressors. Its coefficient is
\(\E[UD]/\E[U^2]=b/2\). The type-\(B\) predictions become
\(b/6,2b/3,7b/6\), and the type-\(A\) prediction stays at \(a\).
The projection identity gives
\[
 \mathcal R(f_0)-\mathcal R(f_1)
 = (b/2)^2\,\E[U^2]=p_B b^2/6>0.
\]

When the batch contains type \(A\), \(f_0\) selects type \(A\).
The new fit selects type \(B\) on these batches exactly when
a type-\(B\) candidate with \(U=1\) is present. This costs
\(a-b\) in true gain. The first two draws alone give this event
probability at least \(2(1-p_B)p_B/3\). An improvement in
conditional expected gain can occur only when all candidates
are type \(B\), an event of probability \(p_B^Q\). On that
event, the fixed tie rule gives \(f_0\) mean gain \(2b/3\), and
\(f_1\) attains at most \(b\). Hence for every \(Q\ge2\),
\[
 \begin{aligned}
 V_Q(f_1)-V_Q(f_0)
 &\le \frac{b p_B^Q}{3}-\frac{2(1-p_B)p_B(a-b)}{3}\\
 &\le \frac{p_B}{3}\bigl[b p_B-2(1-p_B)(a-b)\bigr]<0
 \end{aligned}
\]
whenever \(0<p_B<2(a-b)/(b+2(a-b))\). The same distribution
therefore gives both strict inequalities for all \(Q\ge2\).

For the two-candidate identity, let \(\delta=g_1-g_2\) be
the difference in true conditional gains, and let \(W_k\) be
the event that \(f_k\) selects the candidate with strictly
lower true gain. Its regret relative to selecting the higher
gain is \(|\delta|\) on \(W_k\) and zero otherwise. Subtracting
these regrets gives, for any two predictors,
\[
 V_2(f_1)-V_2(f_0)
 = \E[|\delta|\ind_{W_0\setminus W_1}]
   -\E[|\delta|\ind_{W_1\setminus W_0}].
\]
\end{proof}

\section{Data Provenance and Generation}
\label{app:data}

\begin{table}[!htbp]
\centering
\small
\caption{Stored question and answer counts for the seven
within-pool and transfer benchmarks.}
\label{tab:pools}
\begin{tabular}{@{}llrr@{}}
\toprule
Pool & Qwen2.5 & Questions & Answers per question\\
\midrule
MATH & 1.5B & 1,200 & 64\\
DeepMath & 7B & 1,500 & 48\\
HARP & 7B & 1,000 & 64\\
OlympiadBench & 7B & 523 & 64\\
BBH Logic & 1.5B & 500 & 40\\
CMB Multi & 1.5B & 1,197 & 40\\
Zebra Small & 1.5B & 861 & 40\\
\bottomrule
\end{tabular}
\end{table}

\subsection{Question selection}

\paragraph{Math pools.}
The MATH collection comprises 539 Level-4 and 661 Level-5 questions
from the training split of \citet{mathdata}. Its preserved identifiers
define the subset. The initial selection seed was chosen as 42.
The DeepMath-103K subset contains 863 Level-7 and 637 Level-7.5
questions. It was sampled without replacement with seed
\texttt{2026111702}, after excluding earlier pilot and format-holdout
questions by identifier and normalized problem text
\citep{deepmath103k}. HARP includes 180 Level-3, 560 Level-4,
130 Level-5, and 130 Level-6 questions \citep{yue2024harp}.
The OlympiadBench subset includes 459 numerical answers, 50 expressions,
nine tuples, and five intervals \citep{he2024olympiadbench}.
The stored identifiers define these last two subsets.

\paragraph{Choice pools.}
Zebra Small uses the multiple-choice \texttt{mc\_mode}
instances with \(\max(N,M)\leq 4\) in the ZebraLogic collection
\citep{zebra}. BBH Logic uses 250 each of \texttt{logical\_deduction\_three\_objects}
and \texttt{tracking\_shuffled\_objects\_three\_objects}
\citep{bbh}. Both pools expect a single option letter.
CMB Multi takes unique Chinese medical multiple-choice questions
across 84 subjects, with the reference represented as a set of two
or more option letters \citep{cmb}.

\subsection{Generation settings}

All pools use temperature 1. Appendix~\ref{app:prompts} gives the
request prompts.

\paragraph{Qwen2.5-1.5B.}
MATH uses Qwen2.5-1.5B-Instruct served through vLLM with FP16
weights and a 2,048-token output limit. BBH Logic, CMB Multi,
and Zebra Small use Ollama \texttt{qwen2.5:1.5b} with GGUF
Q4\_K\_M weights, \texttt{top\_p}=1, and a 1,024-token limit.

\paragraph{Qwen2.5-7B.}
DeepMath, HARP, and OlympiadBench record \texttt{qwen2.5-7b},
\texttt{top\_p}=1, \texttt{top\_k}=\(-1\), and repetition penalty 1.
DeepMath allows 2,048 output tokens and up to 1,740 reasoning
tokens, with a grammar requiring a boxed final answer.
HARP and OlympiadBench allow 4,096 output and 3,584 reasoning tokens.

\subsection{Frozen grading and token ledger}
\label{app:answer-clustering}

The math pools use frozen judge version \texttt{frozen-judge-1.0.0}
with fingerprint \texttt{d7082cf93870d8ff}. The judge uses canonical
answer extraction and equivalence rules, including stored symbolic
comparison decisions. The symbolic comparison time limit in the
MATH grading protocol is ten seconds. Unresolved comparisons remain
in the frozen records, and an unscorable reference counts as
incorrect in the corresponding replay. The main pool contains 76,800
frozen answer rows. The strict 7B input uses the preserved response
identifiers and token counts, with truncated responses marked as
abstentions. Its generation ledger and replay input agree on recorded
token usage for all 72,000 response rows. The corresponding checks
cover 64,000 HARP and 33,472 OlympiadBench rows.

For single-choice tasks, a valid answer is a single option letter.
For CMB, the extracted letters are compared as a set. In the math
replay, the first arriving representative supplies the cluster
correctness tag under the frozen scoring convention. That tag is
available for labels and final scoring. The online clustering logic
uses answer equivalence and remains independent of the reference
correctness tag.

\paragraph{Clustering examples.}
For a math answer with no key match, the symbolic search considers
the two largest usable clusters' representatives. This check requires
matching free symbols and equivalence in both directions.
In MATH, \(\boxed{0.5}\) and \(\boxed{\frac{1}{2}}\) share a reduced-rational
key and join one cluster by key lookup. When \(\boxed{2\sqrt{2}}\) arrives
first and \(\boxed{\sqrt{8}}\) arrives next, their keys differ. The second
answer joins the first cluster because both recorded symbolic
comparisons pass.

\subsection{Variation across questions}

\begin{figure}[!htbp]
\centering
\includegraphics[width=0.96\linewidth]{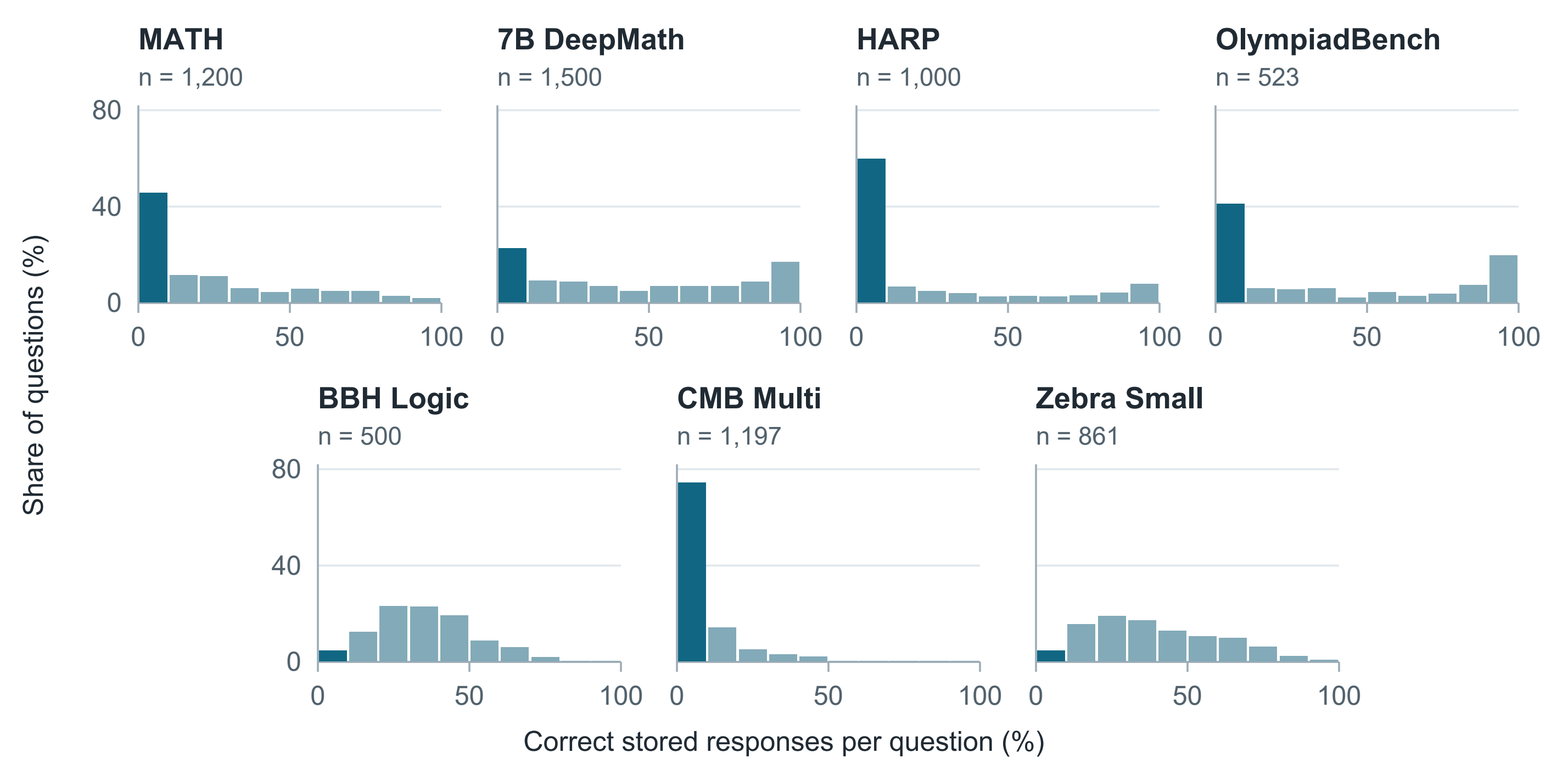}
\caption{The fraction of stored responses judged correct for each
question in seven pools. Bars show the share of questions in each
10-percentage-point bin, with 100\% included in the final bin. Frozen
incorrect and unscorable responses are included in the denominator.}
\label{fig:frozen-pool-accuracy}
\end{figure}

\begin{figure}[!htbp]
\centering
\includegraphics[width=0.72\linewidth]{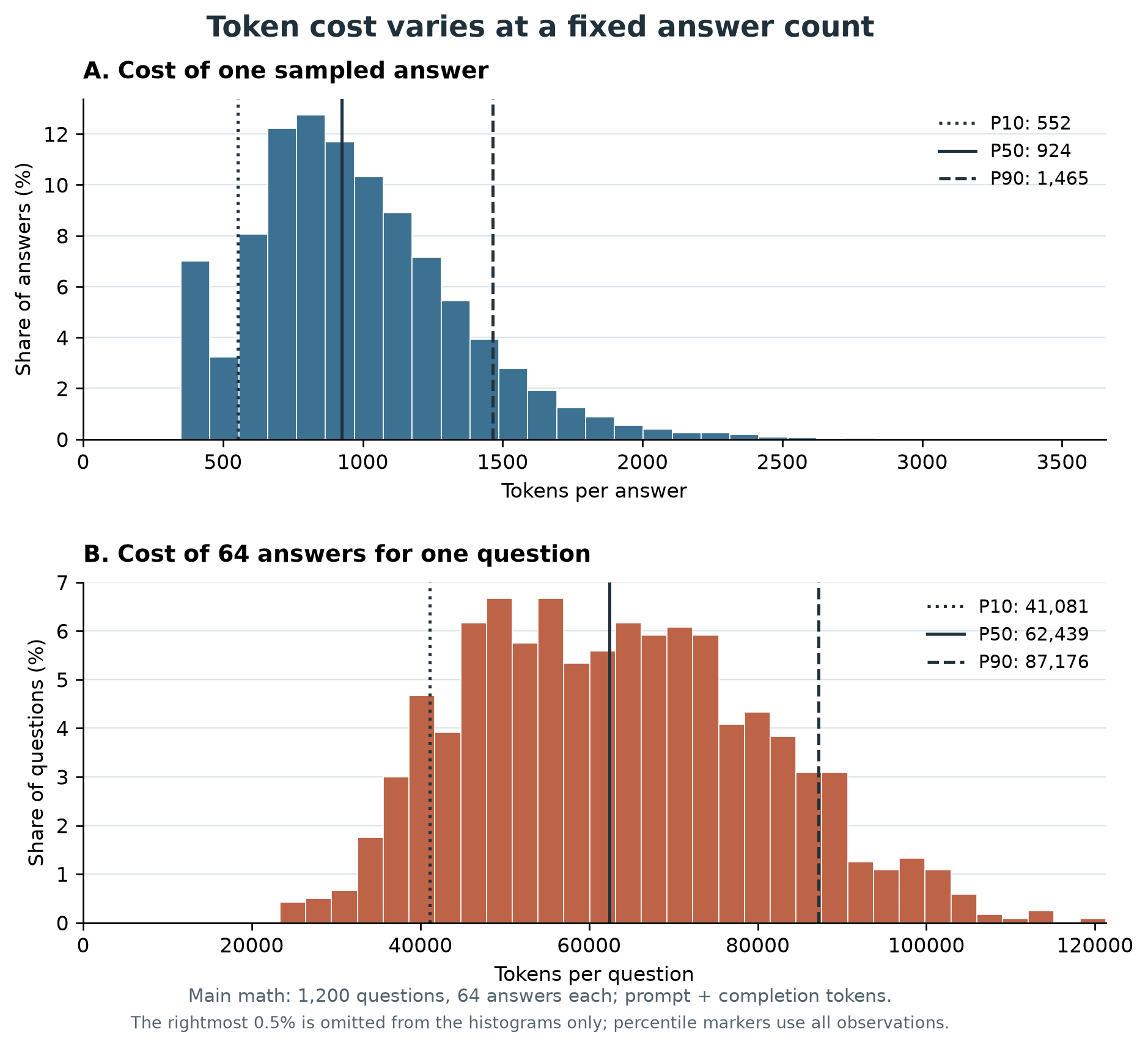}
\caption{MATH prompt and completion token counts per response (top)
and per question at 64 responses (bottom). Percentiles use all
76,800 stored responses or all 1,200 questions, respectively.}
\label{fig:math-token-spread}
\end{figure}

Figure~\ref{fig:frozen-pool-accuracy} shows the distribution of
single-response correctness averaged within each question. The
profiles differ across pools, with 45.7\% of MATH questions and
22.7\% of DeepMath questions below 10\% correct among their stored
responses. Recorded costs also vary at a fixed sample count.
Sampling all 64 MATH responses costs 41,081 tokens at the 10th
percentile and 87,176 at the 90th percentile
(Figure~\ref{fig:math-token-spread}).

\section{Evaluation Protocol}
\label{app:protocol}

\subsection{Shared paths and data splits}
\label{app:splits}

Each question has 100 shared answer orderings for evaluation. At
an operating point, policies start with the same four-answer probe,
reveal the next stored answer whenever a question is selected, and
apply the common terminal vote to each purchased prefix
(Appendix~\ref{app:vote}).

Within a pool, all responses and paths for a question belong to one
of five folds. For MATH, we permute sorted question identifiers with
seed \texttt{20261020} and assign them round-robin. BBH Logic, CMB Multi,
and Zebra Small use balanced folds with the same seed and keep
identical normalized questions together. The other math pools use
preserved fold assignments. Training uses the other four folds
and the orderings in Appendix~\ref{app:theory}. Appendix~\ref{app:transfer}
describes source fitting and overlap exclusions.

\begin{samepage}
\subsection{Matched-accuracy costs and intervals}
\label{app:metrics}

\paragraph{Operating points.}
Equations~\eqref{eq:fold-budget} and~\eqref{eq:target-probe-budget}
give the within-pool and transfer budgets. We use these
common nominal depths.
\begin{itemize}
\setlength{\itemsep}{0pt}
\item \textbf{Within-pool replays.} \(4,8,12,16,20,24,28,32,40\).
\item \textbf{Transfer replays.} every integer from \(4\) to \(20\), followed by
      \(22,24,28,32,36,40\).
\end{itemize}
Depth 4 is the common probe. Depth 40 reveals the full stored pool
for the 40-answer within-pool replays on BBH Logic, CMB Multi, and
Zebra Small, and for transfer routes with a common cap of 40.
For other transfer routes, depth 40 is a budgeted operating point.
Figure~\ref{fig:math-fivefold-cost-accuracy} uses the within-pool
grid above, with the same five held-out folds and 100 shared arrival
paths for all displayed methods.
\end{samepage}

\paragraph{Cost at a target.}
Each response contributes its recorded prompt and completion tokens,
including the probe and any final overshoot. At each depth, average
correctness and cost over paths per question, then over questions.
Sort these points by realized mean cost. Interpolate between the
first point at or above the target accuracy \(\alpha\) and its
predecessor. When the first point is exactly at \(\alpha\), use its
cost. Targets below probe accuracy or above every observed point
have no supported crossing. For the matched-accuracy tables, we compare the integer
number of correct final predictions across the sampled questions
and replay paths with the target accuracy times the number of
question--path outcomes. This preserves exact threshold ties in
both the point estimate and the bootstrap. The two targets for each destination
(Table~\ref{tab:matched-benchmark}) apply to both evaluation designs.

\paragraph{Paired uncertainty.}
Use seed \texttt{20261119} for 10,000 draws of questions with
replacement. Within-pool draws preserve the held-out question
count in each fold. Transfer draws resample the full target pool
with the source fit fixed. Apply the same draw to every method
and recompute each crossing and token saving. The pointwise 95\%
interval uses the 2.5th and 97.5th percentiles of draws with both
crossings. The support percentage reports how many draws met
that condition, out of all 10,000. These estimates condition on
the policies and stored paths.

\subsection{UAB and UAB-refresh under a token budget}
\label{app:uab}

For a prefix \(z\) of length \(n\), write \(u_c(z)\) for the vote
share of cluster \(c\), including the archived abstention bucket.
The normalized entropy and the corresponding probability are
\[
 H(z)=-\frac{\sum_{c:\,u_c(z)>0}u_c(z)\log u_c(z)}{\log n},
 \qquad p(z)=\exp[-H(z)] .
\]
UAB uses \(p_q\) from the common probe \citep{uab}. Its coverage
surrogate \(F_q(n)=1-(1-p_q)^n\) increases by \(p_q(1-p_q)^n\)
on taking one more answer. UAB-refresh uses \(p(z)\) at the
current prefix in that expression. Both token adapters rank
marginal coverage per estimated token, using
Equation~\eqref{eq:cost} and the cost-based admission and stopping
rules of the learned policies. The original UAB uses an answer-count budget.

\subsection{PETS and Blend-ASC replay}
\label{app:pets}
\label{app:blend}

PETS-Online fits quotas on training questions using the vote
pattern after four answers and expected token cost. PETS-Offline
uses a symmetric Dirichlet prior and the unweighted optimistic
knowledge gradient. The math posterior has 16 slots filled by
distinct clusters in arrival order. Choice questions use one slot
per allowed category. All usable clusters enter the final vote.
Abstentions count toward cost. The token adapter divides the
gradient by predicted token cost and uses the common admission
and stopping rules.

Blend-ASC mixes the ASC and PPR ranks from the beta CDF and
density at \(1/2\), using the two leading usable vote counts.
The weight on PPR is the fraction of the answer budget already
spent. The selected question minimizes the weighted rank, with
average ranks for ties and a fixed question order for tied
priorities. We charge realized tokens for those answers.

\subsection{Replay and leakage checks}
\label{app:replay-checks}

We verified that held-out questions were excluded from training fits.
In the audited replays, masking held-out correctness tags preserved
allocation and token spend, and changing unseen answers and lengths
preserved the first choice based on the observed probe.

An independent Blend-ASC implementation reproduced per-question
results on two paths at depths 5, 8, and 16 in all five MATH folds.
For PETS-Offline, an independent scheduler agreed on correctness,
cost, and answer count for 117,372 question records at depths 8 and 16
across 19 settings. Single-worker runs for the frozen-vote controls
and UAB-refresh reproduced paths 0, 49, and 99.

\section{Feature Selection and Gain-Predictor Ablations}
\label{app:feature-width}

\paragraph{Feature selection and held-out check.}
On the development pools in Section~\ref{sec:experiments}, we screened
all 1,023 nonempty subsets of the ten candidate inputs at nominal
depths 5, 8, and 16 with 12 shared replay paths per pool. We reserved
fold 0 of each pool from fitting and scoring during the screen. Each
of the other four folds was scored using a fit on the remaining
three. We ranked subsets by mean accuracy lift over Uniform, giving
equal weight to the pools and depths. Equation~\eqref{eq:features}
gives the selected inputs. Five-fold results on the development
pools are descriptive after selection. On MATH's reserved fold,
the three-feature head uses 3.04\% fewer tokens than the original
ten-feature head at 42\% accuracy.

\paragraph{Gain-predictor controls.}
The ten-feature head adds a block of four vote statistics and a
block of three completion-length statistics to the three inputs
in Equation~\eqref{eq:features}. The vote block contains the leader's
vote share, the distinct cluster count divided by \(n\) (including
the abstention cluster when present), cluster entropy divided by
\(\log n\), and whether the current leader also led at depth
\(\max(1,n-4)\). The length block contains the prefix mean,
the last-four mean, and the prefix population standard deviation,
each divided by 100. Each feature add-back in
Table~\ref{tab:component-controls} adds one block.

The feature comparisons share the signed target and scheduler in
Section~\ref{sec:feature-ablation}. Both original heads use ridge
penalty 10 (Equation~\eqref{eq:ridge-solution}), with matched-accuracy
costs in Table~\ref{tab:within-costs}.
For the retuned comparison, each head independently selects a penalty
from \(\{0.1,1,10,100,1000\}\) and whether to standardize its inputs.
Within each outer training split, we select by signed-target squared
error across four rotating validation folds and refit on all four.
Each fit uses its own training moments for standardization, and the
intercept is unpenalized.

The correction-only control uses the three inputs and assigns label
one to a change from incorrect to correct and zero to all other
outcomes. On DeepMath, both paired intervals for token savings
against this control include zero.

\paragraph{Held-out gain prediction error.}
We score the original gain heads on the same fixed-depth prefixes
at depths \(4\) through \(32\) on all 100 shared paths. The target is
the signed change in vote correctness after the next stored answer.
MSE weights questions, paths, and depths equally. Each within-pool
question is scored by its held-out fold's heads. For transfer, we
use the source-fitted heads and scale the ten-feature head's three
length inputs as in Appendix~\ref{app:transfer}. Pointwise
95\% paired intervals resample target questions, within folds for
the within-pool results.

\begin{samepage}
On MATH, MSE is \(0.0176962\) with three features and \(0.0176657\)
with ten. The interval for the difference (ten minus three) is
\([-3.51,-2.60]\times10^{-5}\), while at \(42\%\) accuracy the
ten-feature head spends 9,403 tokens per question versus 8,493 for
the three-feature head. DeepMath, HARP, and OlympiadBench likewise
show slightly lower MSE for ten features, with paired intervals below
zero and higher token cost at both accuracy targets
(Table~\ref{tab:within-costs}). In transfer, ten features have lower
MSE point estimates in seven of twelve directions. On all five
directions where the paired interval is entirely below zero, the
ten-feature head uses more tokens at both accuracy targets
(Table~\ref{tab:matched-benchmark}).
\end{samepage}

\begin{table}[H]
\centering
\small
\setlength{\tabcolsep}{5pt}
\caption{Matched-accuracy token savings (\%) for the three-feature
controller versus variants. In the last column each feature set
uses its own training-fold ridge setting.}
\label{tab:component-controls}
\begin{tabular}{@{}llrcccc@{}}
\toprule
Pool & Qwen2.5 & Target &
\shortstack{Three plus\\lengths} & \shortstack{All seven\\vote features} &
\shortstack{Correction\\only} &
\shortstack{Ten\\(retuned)}\\
\midrule
MATH & 1.5B & 42\% & 9.7 & 12.9 & 3.5 & 9.8 \\
 & & 43\% & 9.1 & 10.4 & 2.8 & 7.3 \\
\addlinespace[2pt]
DeepMath & 7B & 58\% & 2.9 & 7.6 & 1.0 & 10.3 \\
 &  & 59\% & 6.6 & 28.4 & 1.6 & 29.4 \\
\addlinespace[2pt]
HARP & 7B & 30\% & 5.3 & 2.6 & 2.1 & 4.0 \\
 &  & 31\% & 19.4 & 14.1 & 4.7 & 19.3 \\
\addlinespace[2pt]
OlympiadBench & 7B & 46\% & 4.9 & 0.8 & 0.9 & 3.2 \\
 &  & 47\% & 6.0 & 1.1 & 1.2 & 4.0 \\
\bottomrule
\end{tabular}
\end{table}

\begin{samepage}
\section{Additional Experiments}
\label{app:results}

\subsection{Five-fold within-pool costs}
\label{app:within-pool-costs}
\end{samepage}

\begin{table}[H]
\centering
\small
\setlength{\tabcolsep}{2pt}
\caption{Five-fold within-pool costs at matched accuracy, in thousands of
tokens per question. Bold marks the lowest estimated cost for each target.}
\label{tab:within-costs}
\begin{tabular*}{\textwidth}{@{\extracolsep{\fill}}llrrrrrrrrr@{}}
\toprule
& & & \multicolumn{8}{c}{Thousands of tokens per question \(\downarrow\)} \\
\cmidrule(lr){4-11}
 &  &  &  & \multicolumn{2}{c}{PETS} & \multicolumn{2}{c}{UAB}
 & & \multicolumn{2}{c}{Ours} \\
\cmidrule(lr){5-6}\cmidrule(lr){7-8}\cmidrule(lr){10-11}
Pool & Qwen2.5 & Target &
Uniform & Online & Offline &
Probe & Refresh & \shortstack[r]{Blend-\\ASC} &
\shortstack[r]{Ten\\features} &
Three \\
\midrule
MATH & 1.5B & 42\% & 12.64 & 11.57 & 12.12 & 11.42 & 11.19 & 10.86 & 9.40 & \textbf{8.49} \\
 &  & 43\% & 14.75 & 13.41 & 14.35 & 13.31 & 12.96 & 12.40 & 10.82 & \textbf{10.05} \\
\addlinespace[2pt]
DeepMath & 7B & 58\% & 11.78 & 9.13 & 8.46 & 9.31 & 8.85 & 9.43 & 8.59 & \textbf{7.69} \\
 &  & 59\% & 18.79 & 13.71 & 11.65 & 13.98 & 13.12 & 12.33 & 14.92 & \textbf{10.60} \\
\addlinespace[2pt]
HARP & 7B & 30\% & 10.37 & 9.33 & 10.67 & 9.24 & 9.23 & 8.87 & 8.91 & \textbf{8.59} \\
 &  & 31\% & 15.44 & 13.65 & 14.70 & 13.59 & 13.33 & 11.29 & 13.12 & \textbf{10.73} \\
\addlinespace[2pt]
OlympiadBench & 7B & 46\% & 7.09 & 6.60 & 7.01 & 6.61 & 6.63 & 7.05 & 6.62 & \textbf{6.48} \\
 &  & 47\% & 8.35 & 7.64 & 8.24 & 7.66 & 7.68 & 8.30 & 7.68 & \textbf{7.48} \\
\addlinespace[2pt]
BBH Logic & 1.5B & 36\% & 6.91 & 6.61 & \textbf{5.16} & 6.31 & 5.67 & 6.62 & 7.18 & 6.35 \\
 &  & 36.5\% & 13.38 & 11.74 & \textbf{6.47} & 12.21 & 11.56 & 9.06 & 11.63 & 8.59 \\
\addlinespace[2pt]
CMB Multi & 1.5B & 11.5\% & 6.27 & 6.66 & 9.70 & 5.92 & 5.75 & 5.01 & 4.92 & \textbf{4.85} \\
 &  & 12\% & 8.40 & 8.66 & 11.67 & 7.94 & 7.72 & 6.63 & 6.80 & \textbf{6.50} \\
\addlinespace[2pt]
Zebra Small & 1.5B & 43\% & 11.25 & 12.21 & 8.96 & 12.29 & 11.47 & 11.02 & \textbf{7.61} & 10.24 \\
 &  & 43.5\% & 18.18 & 18.08 & 14.85 & 20.74 & 17.98 & 16.95 & \textbf{12.25} & 17.12 \\
\bottomrule
\end{tabular*}
\end{table}

\begin{samepage}
\subsection{Transfer and feature-width comparisons}
\label{app:transfer}

\paragraph{Source fits and overlap.}
Each route uses one fit on the retained source questions. We
check exact overlap across the MATH pairs after normalizing
question text and LaTeX, and review high-similarity pairs for
HARP and OlympiadBench. MATH--HARP has 54 exact matches and 72
flagged pairs in total, and MATH--OlympiadBench has one flagged
pair. We exclude the flagged source questions, keep the full
target pool, and recompute fits, priors, and PETS-Online quotas.
\end{samepage}

\begin{table}[H]
\centering
\small
\caption{Source-side fitting and target-set sizes. The prior is the
source mean completion length before the target is processed.}
\label{tab:source-fit}
\begin{tabular}{@{}lrrrrr@{}}
\toprule
Direction & Retained source & Excluded source & Target & Cap & Prior (tokens)\\
\midrule
MATH \(\to\) DeepMath & 1,200 & 0 & 1,500 & 48 & 531.56 \\
DeepMath \(\to\) MATH & 1,500 & 0 & 1,200 & 48 & 837.23 \\
MATH \(\to\) HARP & 1,128 & 72 & 1,000 & 64 & 522.29 \\
HARP \(\to\) MATH & 928 & 72 & 1,200 & 64 & 1002.62 \\
MATH \(\to\) OlympiadBench & 1,199 & 1 & 523 & 64 & 531.57 \\
OlympiadBench \(\to\) MATH & 522 & 1 & 1,200 & 64 & 872.05 \\
MATH \(\to\) BBH Logic & 1,200 & 0 & 500 & 40 & 531.56 \\
BBH Logic \(\to\) MATH & 500 & 0 & 1,200 & 40 & 148.57 \\
MATH \(\to\) CMB Multi & 1,200 & 0 & 1,197 & 40 & 531.56 \\
CMB Multi \(\to\) MATH & 1,197 & 0 & 1,200 & 40 & 242.05 \\
MATH \(\to\) Zebra Small & 1,200 & 0 & 861 & 40 & 531.56 \\
Zebra Small \(\to\) MATH & 861 & 0 & 1,200 & 40 & 266.23 \\
\bottomrule
\end{tabular}
\end{table}

\paragraph{Ten-feature transfer protocol.}
The ten-feature head in Table~\ref{tab:matched-benchmark} is fitted
on raw source features and uses probe-based length scaling at test
time. Both feature widths use the same signed targets, retained
source questions, and four training orderings.
Let \(\mu_S\) be the retained source pool's mean completion length
(Equation~\eqref{eq:completion-prior}). On target path \(p\), let
\(\ell_{q,j}^{(p)}\) be the completion length of the \(j\)th observed
answer to question \(q\), and let \(\mathcal Q_T\) be the target
question set. The transformation is
\[
 \bar\ell_{T,p}^{(4)}
 =\frac{1}{4|\mathcal Q_T|}
 \sum_{q\in\mathcal Q_T}\sum_{j=1}^{4}\ell_{q,j}^{(p)},
 \qquad
 \widetilde{x}^{\mathrm{len}}_{T,p}(z)
 =x^{\mathrm{len}}_{T,p}(z)\frac{\mu_S}{\bar\ell_{T,p}^{(4)}}.
\]
The multiplier uses the four observed probe answers per question
and is shared across the target questions on that path. It scales
the three completion-length inputs in \(x^{\mathrm{len}}_{T,p}(z)\),
namely the prefix mean, the last-four mean, and the prefix standard
deviation, each in units of 100 tokens. The cost forecast uses
unscaled lengths with the source prior, and replay charges actual
recorded tokens.

\paragraph{Transfer uncertainty.}
For MATH-to-BBH Logic, the paired intervals for savings over
Uniform include zero at \(36\%\) and \(36.5\%\) accuracy.
Both methods cross the target in \(70.25\%\) and \(66.97\%\)
of draws, respectively (Appendix~\ref{app:metrics}).

\subsection{Allocation controls}
\label{app:prefix-refresh}

\paragraph{Freezing vote inputs or predicted gain.}
The frozen-input head is refitted on the original training folds
with the same ridge objective. Both freeze controls retain live
cost forecasts and the same scheduling rule.

\begin{table}[H]
\centering
\small
\caption{Within-pool tokens per question at matched accuracy for the
live signed gain, frozen vote inputs with a refitted head, and a
gain prediction frozen after probing.}
\label{tab:refresh-cost}
\begin{tabular}{@{}llrrrr@{}}
\toprule
Pool & Qwen2.5 & Target & Live gain & Frozen vote inputs & Frozen gain \\
\midrule
MATH & 1.5B & 42\% & 8,493 & 10,885 & 19,106 \\
DeepMath & 7B & 58\% & 7,686 & 9,974 & 15,568 \\
\bottomrule
\end{tabular}
\end{table}

\phantomsection
\label{app:batch-size}
\paragraph{Smaller batches.}
We split each held-out fold into one, two, or four balanced
batches for each arrival path. The policies share these nested
partitions, training folds, and completion priors. The nominal
depths are 4--14, 16, 20, and 24, with budgets set by
Equation~\eqref{eq:fold-budget}. At \(42\%\) accuracy on MATH
with 60 questions per batch, the allocator uses 8,396 versus
11,031 tokens per question for UAB-refresh. At \(58\%\) on
DeepMath with 75 questions per batch, it uses 7,136 versus 8,710.

\begin{table}[H]
\centering
\small
\caption{Percentage of held-out Uniform prefixes where one more
answer could change or establish the plurality leader. At depth
\(d\), we apply the vote-change rule in Section~\ref{sec:vote-changes}
to the first \(d\) answers on each of the 100 shared paths per
question.}
\label{tab:one-vote-pivot}
\begin{tabular}{@{}lrrrr@{}}
\toprule
Pool & \(d=4\) & \(d=8\) & \(d=16\) & \(d=32\) \\
\midrule
MATH & 69.35 & 54.27 & 39.33 & 26.72 \\
DeepMath & 33.94 & 21.37 & 12.96 & 7.67 \\
HARP & 58.76 & 44.41 & 30.92 & 20.15 \\
OlympiadBench & 43.91 & 31.08 & 20.36 & 12.85 \\
\bottomrule
\end{tabular}
\end{table}

\section{Generation Prompts}
\label{app:prompts}

Substitute the question text for \texttt{\{problem\}}. The requests
use zero-shot prompts without a system message or a solved example.

\lstset{basicstyle=\ttfamily\scriptsize,breaklines=true,
  columns=fullflexible,keepspaces=true,aboveskip=4pt,belowskip=4pt,
  literate={—}{{\textemdash}}1}

\subsection{MATH}
\begin{lstlisting}
Solve the problem. Reason concisely. End your response with the final answer in \boxed{}, in simplest exact form, using LaTeX, without units.

Answer rules — follow them exactly:
1. Output exactly one \boxed{...} on its own final line, and nothing after it.
2. Put only the answer inside \boxed{}: no words, no units, no currency symbols, no thousands separators, no "=" and no "x=".
3. Simplest exact form: use fractions instead of decimals (e.g. \boxed{\frac{3}{4}}), reduced; simplify radicals; keep constants such as \pi symbolic.
4. Keep the answer's structure: a coordinate pair or tuple keeps its parentheses and commas (e.g. \boxed{(3,-2)}); a set or interval uses standard notation (e.g. \boxed{(-\infty,3)\cup(9,36]}); a base-n answer puts the base as a subscript (e.g. \boxed{2516_{8}}); a matrix or vector may use pmatrix or array.
5. If several quantities are asked for, put them all inside the same \boxed{}, separated by commas.
6. Keep the reasoning to a few lines: do not restate the problem, and do not add any summary after the boxed answer.
7. If you are unsure, still commit to your single best answer inside \boxed{}; never leave it empty.

Problem:
{problem}
\end{lstlisting}

\subsection{BBH Logic, Zebra Small, and CMB Multi}

The common stem ends at rule 4. Join it to the continuation for the
desired pool with one newline. Each continuation includes the question
placeholder.

\begin{lstlisting}
Solve the problem by writing your reasoning FIRST — clue by clue / step by step. Do not guess and do not jump straight to the answer.

Reply in exactly this two-part format:
Reasoning: <your reasoning here. Work through the problem one step at a time; for a logic puzzle, go through the clues one by one and say what each clue fixes or rules out. Write at least 5 sentences (about 80 words). Do NOT put the final answer in this part.>
Answer: \boxed{<final answer>}

Rules — follow them exactly:
1. Start your reply with the literal word "Reasoning:" followed by real reasoning; restating the problem, or writing only a conclusion, does NOT count as reasoning.
2. After the reasoning, start a new line with "Answer:" followed by exactly one \boxed{...}; write nothing after it.
3. A reply whose reasoning part is shorter than about 40 words is invalid — think it through properly before you answer.
4. If you are unsure, still commit to your single best answer inside \boxed{}; never leave it empty.
\end{lstlisting}

\noindent
\begin{minipage}[t]{0.475\linewidth}
\textbf{BBH Logic and Zebra Small}
\begin{lstlisting}
5. This is a single-answer multiple-choice question: put ONLY the option letter inside \boxed{} (e.g. \boxed{C}).
6. Do not write the option text, do not write multiple letters.

Problem:
{problem}
\end{lstlisting}
\end{minipage}\hfill
\begin{minipage}[t]{0.475\linewidth}
\textbf{CMB Multi}
\begin{lstlisting}
5. This is a multiple-answer question: there are TWO OR MORE correct options.
6. Put ALL correct option letters inside ONE \boxed{}, in alphabetical order and without separators (e.g. \boxed{ACD}).
7. Do not write the option text; letters only.

Problem:
{problem}
\end{lstlisting}
\end{minipage}

\subsection{DeepMath, HARP, and OlympiadBench}
\begin{lstlisting}
Solve the problem step by step. Give the simplest exact answer unless an approximation is requested. Finish with exactly one \boxed{...} on its own line, containing only the final mathematical answer. When your reasoning is complete, write <FINAL> on a separate line immediately before the boxed answer.

{problem}
\end{lstlisting}

\end{document}